\pdfoutput=1
\documentclass[10pt,twocolumn,letterpaper]{article}
\usepackage[pagenumbers]{cvpr}
\usepackage{caption}
\usepackage[T1]{fontenc}
\usepackage{microtype}
\usepackage{multirow}
\usepackage{enumitem}
\usepackage{array}
\usepackage{colortbl}
\newenvironment{apptable}{\par\addvspace{\intextsep}\noindent
  \begin{minipage}{\linewidth}\captionsetup{type=table}}
  {\end{minipage}\par\addvspace{\intextsep}}
\newenvironment{appfigure}{\par\addvspace{\intextsep}\noindent
  \begin{minipage}{\linewidth}\captionsetup{type=figure}}
  {\end{minipage}\par\addvspace{\intextsep}}
\DeclareFontShape{OMX}{cmex}{m}{n}{<->cmex10}{}
\definecolor{cowmteal}{HTML}{167C80}
\definecolor{cowmblue}{HTML}{285A87}
\definecolor{cowmshade}{HTML}{EFF7F7}
\newcommand{\cowm}{\textit{CoWM}}
\newcommand{\cowmp}{\textit{CoWM-Prediction}}
\newcommand{\cowms}{\textit{CoWM-Selection}}
\newcommand{\cowmr}{\textit{CoWM-Refinement}}
\newcommand{\sr}[2]{$#1\,\pm\,#2$}
\newcommand{\srb}[2]{$\mathbf{#1}\,\pm\,#2$}
\def\CoWMFirstLabel#1,#2\relax{#1}
\newcommand{\suppref}[2]{\hyperref[\CoWMFirstLabel#1,\relax]{#2 of the supplement}}
\newcommand{\mainref}[2]{\hyperref[\CoWMFirstLabel#1,\relax]{#2 in the main paper}}
\setlist[itemize]{leftmargin=*,topsep=3pt,itemsep=2pt,parsep=0pt}
\setlist[enumerate]{leftmargin=*,topsep=3pt,itemsep=2pt,parsep=0pt}

\definecolor{cvprblue}{rgb}{0.21,0.49,0.74}
\usepackage[pagebackref,breaklinks,colorlinks,allcolors=cvprblue]{hyperref}

\title{CoWM: Budget-Adaptive Latent Planning with Action-Coherent World Model}
\newcommand{\CoWMAuthorNames}{Xin Wen$^{1*}$, Jiahua Ma$^{1*}$, Wangxin Liu$^{2}$, Ruimao Zhang$^{1\dagger}$}
\newcommand{\CoWMAuthorNamesPlain}{Xin Wen, Jiahua Ma, Wangxin Liu, Ruimao Zhang}
\newcommand{\CoWMAffiliations}{$^{1}$Sun Yat-sen University \quad $^{2}$Sunnymist World}
\newcommand{\CoWMAuthorFootnote}{$^{*}$Equal contribution. $^{\dagger}$Corresponding author.}
\author{\CoWMAuthorNames\\[2pt]{\normalfont\normalsize\CoWMAffiliations}}

\makeatletter
\hypersetup{pdftitle={\@title},pdfauthor={\CoWMAuthorNamesPlain}}
\makeatother

\begin{document}
\raggedbottom
\maketitle
\begingroup
\renewcommand\thefootnote{}%
\begin{NoHyper}\footnotetext{\CoWMAuthorFootnote}\end{NoHyper}%
\endgroup

\begin{abstract}
JEPA-based world models have emerged as a promising approach to visual planning by learning environment dynamics in latent space. However, translating predicted dynamics into control actions often relies on computationally expensive online planning, such as Model Predictive Control (MPC), limiting their applicability on resource-constrained platforms. In this work, we propose \cowm, a lightweight action-coherent world model that enables budget-adaptive planning by replacing iterative proposal-distribution optimization with learned action proposal generation and parallel future evaluation. CoWM integrates a flow-matching-based Action Head and an action-conditioned Latent Head within a shared diffusion transformer (DiT), promoting compatibility between generated actions and their predicted futures through shared representations and estimated-action inputs during training. To accommodate varying computational budgets, CoWM introduces a budget-adaptive inference framework with three modes, namely \cowmp{} for direct action execution, \cowms{} for parallel proposal evaluation and selection, and \cowmr{} for bounded gradient-based refinement. This framework enables flexible latency–quality trade-offs without retraining. We evaluate CoWM on eight visual-control tasks across four computing platforms. On the standard benchmark, \cowms{} achieves a mean success rate of 98.25\% with only 10.65M parameters, while delivering a 2.87–9.23× speedup over LeFlow in decision latency across all four platforms.
\end{abstract}

\section{Introduction}
\label{sec:introduction}

\begin{figure}[t]
\centering
\includegraphics[width=\columnwidth]{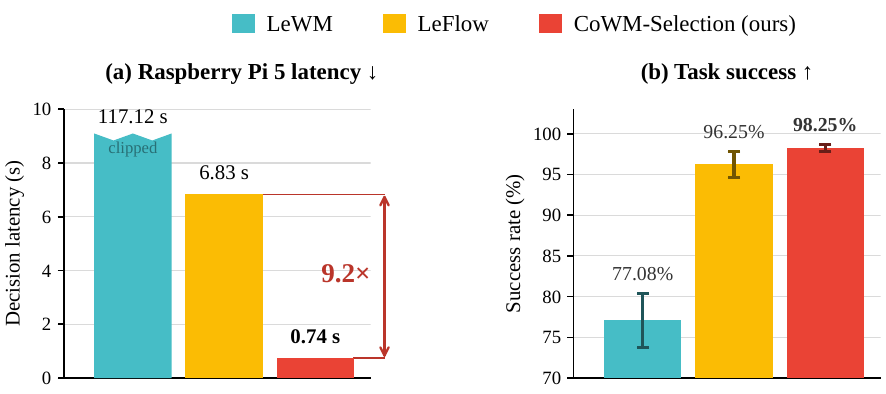}
\caption{\textbf{Faster planning with higher success.} Four-task averages of Raspberry Pi 5 CPU decision latency (left) and standard-benchmark success rate (right). Error bars show the standard deviation across six evaluation seeds after averaging over tasks.}
\label{fig:overview}
\end{figure}

JEPA-based world models~\cite{assran2023ijepa,bardes2024vjepa,assran2025vjepa2,balestriero2025lejepa} enable visual planning by modeling dynamics in latent space~\cite{zhou2024dinowm,maes2026lewm,gao2026fastlewm}. However, translating predicted dynamics into control actions often relies on online planning, typically formulated as Model Predictive Control (MPC). Such online planning can incur substantial computational overhead, particularly on resource-constrained platforms. As shown in Fig.~\ref{fig:overview}, existing methods require more than 5 seconds per planning step on a Raspberry Pi 5, making real-time control challenging.

A major source of computational overhead in MPC-based planning (\eg, Cross-Entropy Method, CEM) arises from iterative trajectory optimization. Specifically, CEM iteratively samples $N$ candidate action sequences from a parameterized proposal distribution, evaluates their predicted futures using the world model, and updates the distribution based on the top-$K$ candidates. While this process progressively improves trajectory quality, its repeated sampling and evaluation incur substantial computational costs. Moreover, the computational resources available for planning vary across deployment platforms, making a fixed inference configuration unsuitable for all settings. This motivates a central question: \emph{how can a single lightweight world model support effective planning under varying computational budgets while balancing decision latency and planning quality?}

To address this challenge, we propose \cowm, a lightweight action-coherent world model for budget-adaptive latent planning. Rather than relying on iterative online sampling and proposal-distribution updates, \cowm{} employs an Action Head to generate high-quality candidate action sequences. A Latent Head then predicts their corresponding future latent representations in parallel. To accommodate varying computational budgets, \cowm{} introduces a budget-adaptive inference framework with three inference modes: (1) \cowmp, which directly executes a generated action proposal without additional evaluation; (2) \cowms, which evaluates multiple proposals based on their predicted futures and selects the one with the lowest predicted goal cost; and (3) \cowmr, which further refines the selected action sequence through $K$ bounded gradient-based updates. These modes offer different latency--quality trade-offs, allowing the same trained model to accommodate varying computational budgets without retraining.

Architecturally, \cowm{} integrates action-proposal generation and future-latent prediction within a lightweight shared diffusion transformer (DiT), avoiding the need for separate action-generation and dynamics backbones. Specifically, the Action Head is trained using flow matching to generate goal-conditioned action proposals, while the Latent Head predicts the corresponding future latent representations conditioned on these actions. This action-coherent design couples action generation with action-conditioned future prediction through shared representations and estimated-action inputs.

We evaluate \cowm{} on eight visual-control tasks across four computing platforms, assessing both control performance and inference efficiency. We further characterize how different inference configurations trade off latency and success under varying computational budgets. \cowms{} and \cowmr{} achieve higher mean success rates than LeFlow on both standard and extended task suites. On the standard benchmark, \cowms{} achieves a mean success rate of 98.25\% with only 10.65M parameters, while achieving a $2.87\text{--}9.23\times$ speedup in decision latency over LeFlow across all four platforms.

Our main \textbf{contributions} are summarized as follows:
\begin{itemize}
    \item \textbf{A budget-adaptive latent planning framework.}
    We replace iterative CEM-style trajectory sampling and proposal-distribution optimization with learned action proposal generation and parallel future evaluation. The framework allocates computation across action proposal generation, candidate evaluation, and bounded action refinement, providing flexible latency--quality trade-offs under different computational budgets without retraining.

    \item \textbf{A lightweight action-coherent architecture.}
    We integrate a goal-conditioned Action Head and an action-conditioned Latent Head within a shared DiT, reducing architectural complexity. The Latent Head predicts future latents conditioned on actions generated by the Action Head, while estimated-action inputs during training further promote compatibility between generated actions and their predicted futures.
    
    \item \textbf{Cross-platform evaluation of planning efficiency and effectiveness.}
    We evaluate \cowm{} across eight visual-control tasks and four computing platforms, demonstrating its control performance and computational efficiency. We further characterize latency–success trade-offs across inference configurations, revealing platform-dependent preferences for allocating computation between candidate evaluation and action refinement.
\end{itemize}

\section{Related Work}
\label{sec:related}

\paragraph{Latent World Models for Planning.}

JEPA-based world models enable visual planning by learning environment dynamics in compact latent space~\cite{zhou2024dinowm,assran2025vjepa2,maes2026lewm}. In reward-free visual goal-conditioned control, online planning often relies on iterative trajectory optimization, such as CEM~\cite{rubinstein2004cross}, which repeatedly samples candidate action sequences, evaluates their predicted futures, and updates the proposal distribution~\cite{sobal2025pldm,zhou2024dinowm,assran2025vjepa2,maes2026lewm}.
Recent methods reduce this cost in different ways. Fast-LeWM~\cite{gao2026fastlewm} accelerates candidate evaluation through action-prefix prediction, avoiding autoregressive rollout by predicting future latents in parallel. LeFlow~\cite{huang2026leflow} generates latent trajectories with a flow model and decodes them into action proposals. However, inference remains costly on resource-constrained platforms, since Fast-LeWM retains iterative proposal-distribution updates and LeFlow evaluates proposals through autoregressive latent rollouts. CoWM addresses these costs with a lightweight action-coherent model and a budget-adaptive inference framework that balances decision latency and planning quality across different computational budgets.

\paragraph{Joint World--Action Learning and Inference.}

Joint world--action modeling connects future prediction with action learning, offering complementary benefits for policy learning, predictive representations, and planning. Existing approaches explore different ways to couple the two objectives, ranging from shared autoregressive architectures and joint video--action diffusion~\cite{wu2024gr1,cen2025worldvla,shen2025videovla,zhu2025uwm} to feature-level alignment~\cite{zheng2025flare}. $\tau_0$-WM~\cite{zhou2026tauwm} studies the benefits of unified video--action learning and leverages heterogeneous interaction data for learning generalizable world--action models, with additional test-time candidate evaluation and rectification. Concurrent with our work, OneWM~\cite{su2026onewm} investigates the reciprocal benefits of world modeling and action learning under unified causal training, while three independent works named LeWAM~\cite{fang2026lewam,fu2026lewam,hegde2026lewam} explore complementary directions in JEPA-based world--action modeling, including representation learning, joint action generation and future prediction, and diffusion-steering-based planning. These works establish the benefits of joint world--action learning, while CoWM investigates how action-coherent modeling can support budget-adaptive planning through selectable inference modes, balancing decision latency and planning quality across platforms with different computational resources.

Another line of work focuses on accelerating inference in video--action models. Fast-WAM~\cite{yuan2026fastwam} removes explicit future generation at deployment, while Faster-WAM~\cite{zhao2026fasterwam} reduces video--action interaction through sparse future conditioning. In contrast, CoWM investigates budget-adaptive latent planning, allocating computation across action generation, candidate evaluation, and action refinement to balance decision latency and planning quality across platforms with different computational resources.

\section{Action-Coherent World Model}
\label{sec:method}

\begin{figure*}[t]
\centering
\includegraphics[width=\textwidth]{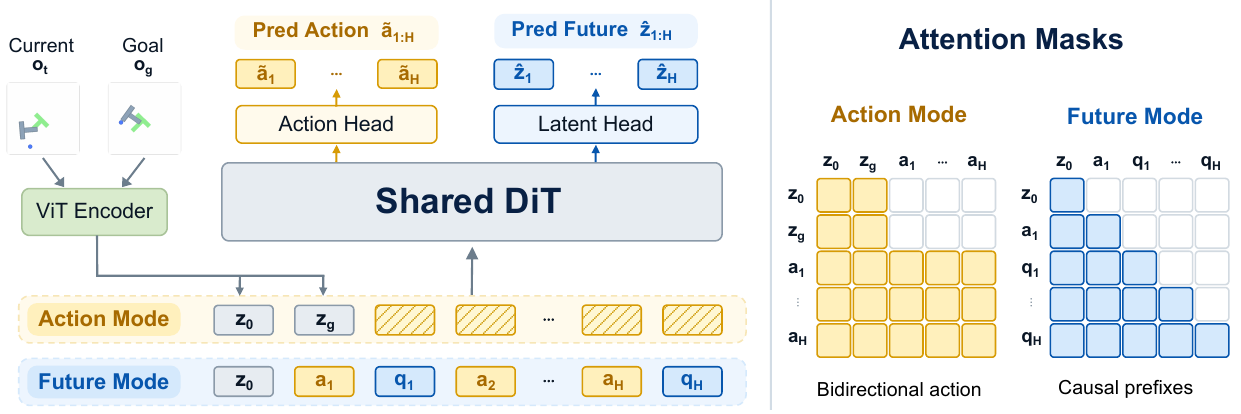}
\caption{\textbf{One shared DiT for action generation and future prediction.} A visual encoder maps observations to latent embeddings. Action mode uses current and goal latents with noisy action tokens, whose bidirectional attention models dependencies across the action sequence. Its velocity outputs are integrated to generate actions. Future mode uses the current latent, supplied actions and learned queries. Causal attention lets each query $q_h$ attend to the token prefix $[z_0,a_1,q_1,\ldots,a_h,q_h]$, and all future latents are predicted in parallel.}
\label{fig:architecture}
\end{figure*}

In this section, we first formulate the latent planning problem, then describe CoWM's model and joint training, followed by its inference procedures for different computational budgets.

\subsection{Problem formulation}
We consider goal-conditioned latent planning. Given a current observation $o_0$ and a goal observation $o_g$, a visual encoder $f_\phi$ maps them to latent embeddings $z_0=f_\phi(o_0)$ and $z_g=f_\phi(o_g)$ in $\mathbb R^d$. We plan over $H$ action blocks, each containing $k$ primitive actions, and seek a sequence $\mathbf a=a_{1:H}$ whose predicted future latents approach $z_g$.

\subsection{Action-coherent architecture}
\label{sec:shared_architecture}
CoWM uses a shared DiT backbone to generate action sequences and predict their corresponding future latents:
\begin{equation}
 \mathbf a=G_\theta(z_0,z_g;\epsilon,S),
 \qquad
 \hat{\mathbf z}_{1:H}=F_\theta(z_0,\mathbf a).
 \label{eq:method_interfaces}
\end{equation}

We refer to this design as action coherence, where action generation and future prediction share representations, and the future predictor is trained with action estimates from the action generator.
In action mode, $G_\theta$ generates an action sequence from Gaussian noise $\epsilon$ using $S$ flow steps; in future mode, $F_\theta$ predicts future visual embeddings from the current latent and an action sequence. We denote the action/future network parameters by $\theta$ and the visual-encoder parameters by $\phi$. Both modes share the visual encoder and a six-layer DiT~\cite{peebles2023dit}. Separate input projections embed visual latents and action blocks. The Action Head and Latent Head are separate linear heads that predict action velocities and future latents, respectively. The two modes use different token sequences and attention masks, as illustrated in \cref{fig:architecture}.

\paragraph{Goal-conditioned action generation.}
We use conditional flow matching~\cite{lipman2022flow} to learn a goal-conditioned velocity field $v_\theta(x_\tau,\tau;z_0,z_g)$. For recorded actions $\mathbf a$, Gaussian noise $\epsilon\sim\mathcal N(0,I)$, and $\tau\sim\mathcal U[0,1]$, we form $x_\tau=(1-\tau)\epsilon+\tau\mathbf a$ and match the target velocity $\mathbf a-\epsilon$:
\begin{equation}
 \mathcal L_{\rm act}
 =\mathbb E\bigl[
 \operatorname{mse}\bigl(
 v_\theta(x_\tau,\tau;z_0,z_g),\mathbf a-\epsilon
 \bigr)\bigr].
 \label{eq:action_loss}
\end{equation}

At flow time $\tau$, the DiT takes the token sequence $[z_0,z_g,x_\tau^{1},\ldots,x_\tau^{H}]$, where $x_\tau^{h}$ is the $h$-th block of $x_\tau$. Each action token attends to both observation latents and all action tokens, supporting temporal coordination across the jointly generated action sequence~\cite{zhao2023act}.

At inference, we initialize $x^{(0)}=\epsilon$ and take $S$ Euler steps at flow times $\tau_\ell=\ell/S$:
\begin{equation}
 x^{(\ell+1)}
 =x^{(\ell)}
 +\frac{1}{S}v_\theta(x^{(\ell)},\tau_\ell;z_0,z_g),
 \label{eq:action_sampling}
\end{equation}
for $\ell=0,\ldots,S-1$, yielding $G_\theta(z_0,z_g;\epsilon,S)=x^{(S)}$.

\paragraph{Parallel action-conditioned future prediction.}
To predict future latents in parallel~\cite{gao2026fastlewm},
the future mode takes the token sequence $[z_0,a_1,q_1,\ldots,a_H,q_H]$,
where $q_h$ is a learned future-latent query with positional
information.
A causal attention mask allows each query $q_h$ to attend to the token prefix $[z_0,a_1,q_1,\ldots,a_h,q_h]$, comprising the current latent, actions $a_{1:h}$ and queries $q_{1:h}$, while excluding all later tokens.
All queries are supplied together, so $F_\theta$ predicts the full latent sequence in a single forward pass, without costly autoregressive rollout.

\subsection{Joint training}
\label{sec:coupling}
We jointly train action generation and future prediction through parameter sharing and estimated-action inputs. This allows the future predictor to learn from action estimates produced by the same Action Head used at inference, further promoting compatibility between generated actions and their predicted futures. We train on recorded windows $(o_0,a_1,o_1,\ldots,a_H,o_H)$, where $o_h$ is observed after action block $a_h$. The encoded observations $z_h=f_\phi(o_h)$ provide the future-prediction targets. During training, we use the last observation $o_H$ of each window as the goal for action generation, setting $z_g=f_\phi(o_H)$.

\paragraph{Parameter-sharing coupling.}
Parameter-sharing coupling means using the same visual encoder and DiT backbone for action generation and future prediction to reduce network redundancy. Both task losses update these shared networks, allowing future-prediction supervision to shape the representations used for goal-conditioned action generation.

\paragraph{Action-input coupling.}
At deployment, the future mode scores proposals from the same model's action mode. We therefore also train the predictor on action estimates from the action mode, reusing the flow-matching forward pass to obtain the action estimates by:
\begin{equation}
 \tilde{\mathbf a}
 =x_\tau+(1-\tau)v_\theta(x_\tau,\tau;z_0,z_g).
 \label{eq:clean}
\end{equation}
We mix these estimates with recorded action sequences:
\begin{equation}
 \mathbf a^{\rm in}=(1-m)\mathbf a+m\operatorname{sg}(\tilde{\mathbf a}).
 \label{eq:action_mixture}
\end{equation}
For each sequence at epoch $e$, $m=1$ with probability $p_e$ selects the estimated actions, while $m=0$ selects the recorded actions. Both inputs retain the recorded future embeddings as targets, making the estimated-action branch an action-input augmentation. The operator $\operatorname{sg}$ stops gradients through the action estimates. The mixing schedule and flow-time weights are provided in \suppref{app:training_recipe}{the training recipe}. The effect of allowing gradients to flow through the action estimates is further examined in \suppref{app:action_gradient}{the action-gradient analysis}.

\paragraph{Joint objective.}
We jointly optimize action generation, future prediction and representation regularization:
\begin{equation}
 \mathcal L=\mathcal L_{\rm act}
 +\lambda_{\rm fut}\mathcal L_{\rm fut}
 +\lambda_{\rm reg}\mathcal L_{\rm SIGReg}.
 \label{eq:joint}
\end{equation}
Here, $\mathcal L_{\rm act}$ is the flow-matching loss in \cref{eq:action_loss}, and $\mathcal L_{\rm fut}$ is a sample-weighted MSE between $F_\theta(z_0,\mathbf a^{\rm in})$ and the recorded future embeddings $\mathbf z_{1:H}$. We set $\lambda_{\rm fut}=1$ and $\lambda_{\rm reg}=0.09$.
Following LeWM~\cite{maes2026lewm}, we use SIGReg~\cite{balestriero2025lejepa} to regularize the
encoded visual embeddings toward an isotropic Gaussian
distribution to prevent representation collapse.

\subsection{Budget-adaptive inference}
\label{sec:planning}
\begin{figure*}[t]
\centering
\includegraphics[width=\textwidth]{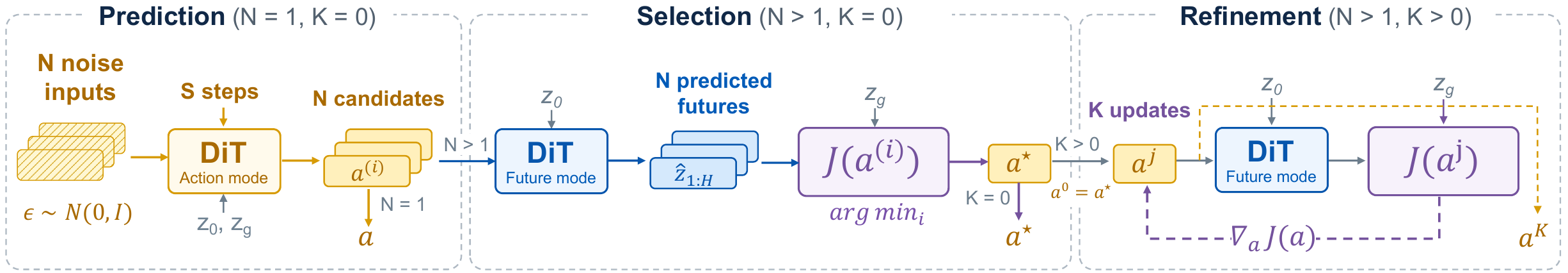}
\caption{\textbf{Budget-adaptive inference in CoWM.} The framework supports three inference modes with different computational requirements. The action mode generates $N$ proposals using $S$ flow steps. Prediction uses a single proposal ($N=1,K=0$). Selection evaluates multiple predicted futures using the goal cost $J$ and selects the lowest-cost proposal ($N>1,K=0$). Refinement further applies $K$ bounded gradient-based updates of the selected sequence ($N>1,K>0$). All DiT blocks share parameters.}
\label{fig:inference}
\end{figure*}

To balance decision latency and planning quality under the computational budget of the deployment platform, CoWM allocates computation across action proposal generation, parallel future evaluation and optional bounded action refinement. These computations give rise to three inference modes: Prediction, Selection and Refinement, as illustrated in \cref{fig:inference}. The inference configuration can be adjusted to meet different computational budgets without retraining.

\paragraph{CoWM-Prediction.}
CoWM-Prediction samples a single proposal $\mathbf a=G_\theta(z_0,z_g;\epsilon,S)$ directly, omitting future prediction, candidate selection and refinement. At a fixed $S$, this mode uses the least computation, requiring only $S$ forward passes through the action mode.

\paragraph{CoWM-Selection.}
CoWM-Selection uses predicted futures to evaluate alternative actions before execution. It samples $N>1$ proposals
$\mathbf a^{(i)}=G_\theta(z_0,z_g;\epsilon_i,S)$
using independent noise, reusing the current and goal
encodings across candidates.
For each candidate $\mathbf a$, the future mode predicts latents $\hat z_h(\mathbf a)$, which we score against the goal:
\begin{equation}
 J(\mathbf a)
 =\frac{1}{d}\sum_{h=1}^{H}w_h
 \bigl\|\hat z_h(\mathbf a)-z_g\bigr\|_p^p,
 \label{eq:score}
\end{equation}
where $\|\cdot\|_p$ denotes the $\ell_p$ norm and $w_h$ are nonnegative horizon weights summing to one.
The proposal whose predicted trajectory has the lowest goal cost is selected:
\begin{equation}
 i^\star=\operatorname*{arg\,min}_{1\leq i\leq N}
 J(\mathbf a^{(i)}),
 \qquad
 \mathbf a^\star=\mathbf a^{(i^\star)}.
 \label{eq:candidate_selection}
\end{equation}
With all candidates processed in one batch, Selection requires $S$ batched forward passes in the action mode and one in the future mode.

\paragraph{CoWM-Refinement.}
With model parameters fixed, CoWM-Refinement uses the gradient $\nabla_{\mathbf a}J(\mathbf a)$ to search for better actions near the selected proposal. Starting from $\mathbf a^0=\mathbf a^\star$, it takes $K$ gradient-based updates with bounded displacement from the initial sequence. This concentrates additional computation on local optimization of one promising candidate. Each update requires a future-mode forward pass and an action-gradient computation. The update rule and action constraints are given in \suppref{app:local_correction}{the refinement implementation}.

\paragraph{Configuration under a latency budget.}
To recommend configurations for different latency budgets, we model mean decision latency as $\widehat T(S,N,K)$ and fit its coefficients to measurements on the target platform. Within the profiled range, this model predicts the latency overhead of increasing $S$, $N$ or $K$, allowing us to screen configurations that are expected to meet a given budget. When task evaluation is practical, we can further evaluate the success rates of these configurations and select the one with the highest success rate among those whose measured mean latency satisfies the budget. This selection process requires no model retraining. The latency model, fitted coefficients and configuration rule are detailed in \suppref{app:snk_analysis}{the budget analysis}.

\section{Experiments}
\label{sec:experiments}

We organize the experiments around four questions.

\noindent\textbf{Q1: Closed-loop control performance.} Does CoWM achieve competitive closed-loop control across standard and extended tasks (\cref{sec:overall})?

\noindent\textbf{Q2: Cross-platform inference efficiency.} How do the decision latencies of CoWM's inference modes compare with those of existing methods across computing platforms (\cref{sec:efficiency})?

\noindent\textbf{Q3: Inference budget allocation.} How do flow steps $S$, candidate count $N$, and refinement updates $K$ affect latency and success, and does the preferred allocation depend on the deployment platform (\cref{sec:budget_results})?

\noindent\textbf{Q4: Training ablations and model diagnostics.} How do parameter sharing and action-input coupling affect control performance? Can CoWM select effective action candidates and retain control-relevant physical information in its latent representations (\cref{sec:training_results})?

\subsection{Experimental setup}
\label{sec:eval_protocol}
\paragraph{Benchmarks.}

Following LeWM~\cite{maes2026lewm}, we adopt four standard visual-control tasks: TwoRoom~\cite{sobal2025pldm}, PushT~\cite{zhou2024dinowm}, Reacher~\cite{tassa2018dmcontrol}, and OGBench Cube-Single~\cite{park2025ogbench}. To further evaluate CoWM under more challenging dynamics and manipulation scenarios, we extend the benchmark with four additional tasks: OGBench Scene~\cite{park2025ogbench}, Finger Turn (hard; hereafter Finger)~\cite{tassa2018dmcontrol}, OGBench Cube-Double~\cite{park2025ogbench}, and FetchSlide~\cite{plappert2018multigoal}.

\paragraph{Baselines.}

We compare four baseline families using their official inference configurations: LeWM for latent world-model planning, Sub-JEPA for improved representations, Fast-LeWM for parallel future prediction, and LeFlow for generative planning. Fast-LeWM-SC additionally uses self-consistency scoring with the same Fast-LeWM checkpoint. On the standard tasks, CoWM, LeWM and Fast-LeWM follow LeWM's visual-backbone setup and train their ViTs from scratch; LeFlow uses its matching frozen LeWM, while Sub-JEPA uses released weights. To support visual representation learning on the more complex extended tasks, all methods use pretrained DeiT-Tiny/16 on these tasks.

\paragraph{Evaluation protocols.}

Each episode uses a recorded observation as the initial state and the observation 25 primitive actions later as the goal. At each planning call, the controller generates a sequence of five action blocks, each containing five primitive actions, and executes the entire 25-action sequence before replanning. Episodes have a maximum horizon of 50 primitive actions, allowing up to two planning calls. We exclude observation--goal pairs whose initial physical state already satisfies the task-specific success criterion for the goal image to avoid confounding the evaluation of control performance.

We report closed-loop success, total system parameters and observation-to-action latency, using one checkpoint per task for all CoWM modes. The main comparison uses one training seed and six evaluation seeds; training ablations and budget scans average over three training seeds. Each checkpoint and configuration receives 50 executions per evaluation seed. Training and task-specific inference details are provided in \suppref{app:training_recipe,app:evaluation}{the training and evaluation protocols}.

\begin{table*}[t]
\caption{\textbf{Closed-loop success (\%).} Mean$\pm$SD over six evaluation seeds. CoWM supports three inference modes  using the same checkpoint. Params.: panel-wise maximum system parameters (M). $^\dagger$Released model weights.}
\label{tab:main_results}
\centering\small
\setlength{\tabcolsep}{4pt}
\begin{tabular}{@{}lrrrrrr@{}}
\toprule
\multicolumn{7}{@{}l}{\textbf{(a) Standard tasks: visual control}} \\
\midrule
Method & Params. (M) & TwoRoom & PushT & Reacher & Cube-Single & Mean \\
\midrule
LeWM~\cite{maes2026lewm} & 18.03 & \sr{86.33}{7.94} & \sr{90.67}{6.15} & \sr{82.33}{3.44} & \sr{49.00}{6.29} & \sr{77.08}{3.31} \\
Sub-JEPA~\cite{zhao2026subjepa}$^\dagger$ & 18.03 & \sr{93.67}{4.46} & \sr{88.00}{6.20} & \sr{82.33}{4.97} & \sr{58.33}{6.86} & \sr{80.58}{2.92} \\
Fast-LeWM~\cite{gao2026fastlewm} & 17.91 & \sr{87.67}{4.63} & \sr{89.67}{4.63} & \sr{80.00}{3.58} & \sr{57.33}{8.16} & \sr{78.67}{3.08} \\
Fast-LeWM-SC~\cite{gao2026fastlewm} & 17.91 & \sr{87.33}{3.93} & \sr{90.33}{8.14} & \sr{83.33}{7.66} & \sr{67.00}{7.35} & \sr{82.00}{4.31} \\
LeFlow~\cite{huang2026leflow} & 32.18 & \srb{99.67}{0.82} & \sr{96.33}{3.88} & \sr{89.00}{5.62} & \srb{100.00}{0.00} & \sr{96.25}{1.60} \\
\midrule
\cowmp & 10.65 & \sr{99.00}{1.10} & \sr{96.00}{2.53} & \sr{81.33}{4.84} & \srb{100.00}{0.00} & \sr{94.08}{1.36} \\
\cowms & 10.65 & \srb{99.67}{0.82} & \sr{97.67}{2.34} & \sr{95.67}{2.94} & \srb{100.00}{0.00} & \sr{98.25}{0.42} \\
\cowmr & 10.65 & \srb{99.67}{0.82} & \srb{98.00}{2.19} & \srb{97.00}{2.76} & \srb{100.00}{0.00} & \srb{98.67}{0.93} \\
\midrule
\multicolumn{7}{@{}l}{\textbf{(b) Extended tasks: dynamics and manipulation}} \\
\midrule
Method & Params. (M) & Scene & Finger Turn (hard) & Cube-Double & FetchSlide & Mean \\
\midrule
LeWM~\cite{maes2026lewm} & 18.06 & \sr{12.00}{4.90} & \sr{38.00}{7.16} & \sr{2.00}{2.19} & \sr{1.67}{2.34} & \sr{13.42}{2.82} \\
Sub-JEPA~\cite{zhao2026subjepa} & 18.06 & \sr{15.33}{5.01} & \sr{45.00}{5.48} & \sr{1.67}{1.51} & \sr{3.00}{2.10} & \sr{16.25}{2.16} \\
Fast-LeWM~\cite{gao2026fastlewm} & 17.94 & \sr{17.33}{3.50} & \sr{36.67}{8.73} & \sr{11.67}{4.63} & \sr{14.00}{2.19} & \sr{19.92}{2.96} \\
Fast-LeWM-SC~\cite{gao2026fastlewm} & 17.94 & \sr{18.33}{3.88} & \sr{33.00}{4.69} & \sr{13.33}{3.93} & \sr{12.33}{4.63} & \sr{19.25}{1.47} \\
LeFlow~\cite{huang2026leflow} & 32.21 & \sr{9.67}{1.51} & \sr{61.67}{6.62} & \sr{23.33}{6.65} & \srb{99.33}{1.03} & \sr{48.50}{2.92} \\
\midrule
\cowmp & 10.67 & \sr{64.00}{5.66} & \sr{47.33}{3.27} & \sr{30.00}{5.37} & \sr{94.67}{2.07} & \sr{59.00}{3.39} \\
\cowms & 10.67 & \sr{65.00}{6.66} & \sr{63.00}{4.15} & \sr{32.67}{4.13} & \sr{99.00}{1.67} & \sr{64.92}{2.89} \\
\cowmr & 10.67 & \srb{66.00}{5.93} & \srb{64.33}{4.46} & \srb{33.00}{2.76} & \srb{99.33}{1.03} & \srb{65.67}{2.56} \\
\bottomrule
\end{tabular}

\end{table*}

\subsection{Closed-loop Control Performance}
\label{sec:overall}
\Cref{tab:main_results} compares closed-loop success across eight tasks, including all three CoWM inference modes.
CoWM-Prediction achieves 94.08\% mean success on the standard tasks without candidate evaluation or refinement, supporting the effectiveness of learned action proposals. On Scene, Prediction reaches 64.00\%, compared with 18.33\% for the strongest baseline. Selection improves success across both benchmarks, raising success over Prediction by 14.3 and 15.7 percentage points on Reacher and Finger, respectively, where precise joint-configuration and fingertip-position matching are required. These results suggest that comparing predicted futures helps distinguish proposals under tight goal tolerances. On the standard tasks, Selection outperforms LeFlow (98.25\% versus 96.25\%) with roughly one-third of the parameters. Refinement further improves mean success on both benchmarks, matching or exceeding Selection on every task and yielding the best overall performance.

\begin{figure*}[t]
\centering
\includegraphics[width=\textwidth]{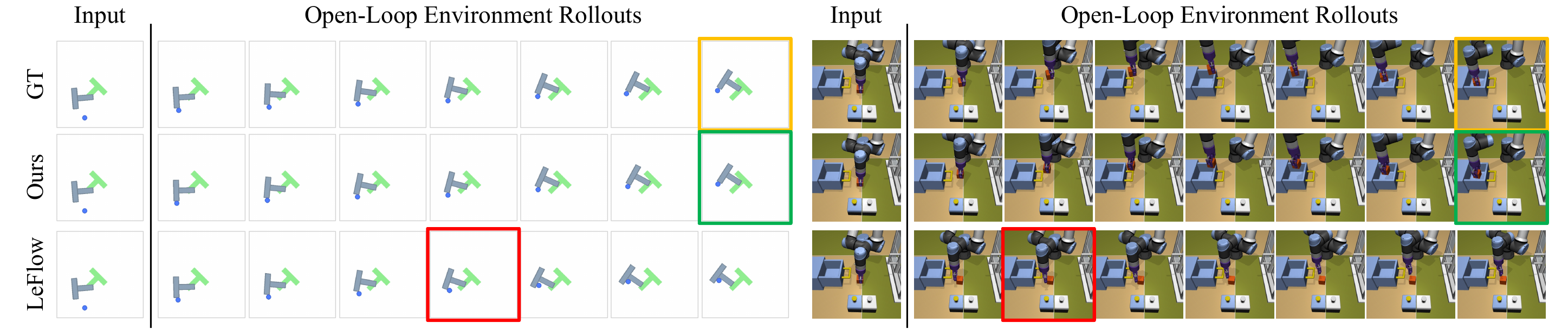}
\caption{\textbf{Open-loop environment rollouts on PushT (left) and Scene (right).} Rows show the reference trajectory (GT) and simulator rollouts of CoWM-Refinement (Ours) and LeFlow from the same initial state and goal. Planned actions are executed for 25 steps without replanning. Orange, green and red boxes mark goals, successful outcomes and rollout deviations, respectively.}
\label{fig:trajectory}
\end{figure*}

\paragraph{Qualitative visualization.}
\Cref{fig:trajectory} compares open-loop rollouts of LeFlow and CoWM-Refinement on PushT and Scene. LeFlow exhibits accumulating deviations on PushT and early failure on Scene, whereas CoWM reaches the goal in both examples. Additional diagnostics show that LeFlow's failure on Scene persists after scorer replacement and when its inverse dynamics model receives encoded demonstration trajectories, suggesting a bottleneck in translating latent transitions into executable actions (\suppref{app:scene_diagnostics}{see the Scene diagnostics}).

\subsection{Cross-platform Inference Efficiency}
\label{sec:efficiency}

\begin{table*}[t]
\caption{\textbf{Decision latency (ms).} Mean latency across the four standard tasks, with ten warm-up calls followed by 250 timed calls per task. $^*$Ten timed calls per task due to latencies exceeding 20 s.}
\label{tab:device_latency}
\centering\small
\setlength{\tabcolsep}{5pt}
\begin{tabular}{@{}lrrrr@{}}
\toprule
Method & \shortstack{Desktop\\RTX 4090} & \shortstack{Laptop\\RTX 3060} & \shortstack{Jetson\\Orin Nano} & \shortstack{Raspberry Pi 5\\CPU} \\
\midrule
\cowmp & 4.33 & 16.65 & 37.87 & 338.12 \\
\cowms & 5.67 & 18.53 & 65.16 & 739.73 \\
\cowmr & 8.98 & 25.89 & 101.20 & 822.68 \\
LeFlow & 16.26 & 58.13 & 351.48 & 6,830.68 \\
Fast-LeWM & 112.53 & 310.17 & 1,780.42 & 27,278.67$^{*}$ \\
Fast-LeWM-SC & 181.55 & 590.52 & 3,390.33 & 51,670.85$^{*}$ \\
Sub-JEPA & 392.28 & 1,946.54 & 11,107.02 & 117,972.44$^{*}$ \\
LeWM & 398.01 & 1,951.54 & 11,120.44 & 117,115.54$^{*}$ \\
\bottomrule
\end{tabular}

\end{table*}

\paragraph{Model efficiency and decision latency.} We measure complete decision latency on the four standard tasks across desktop, laptop and resource-constrained platforms, using the same inference settings as the main comparison (\cref{tab:device_latency}). Across these four platforms, CoWM-Prediction achieves $91.93\text{--}346.38\times$ speedups over LeWM and $3.49\text{--}20.20\times$ over LeFlow, while CoWM-Selection achieves $70.25\text{--}170.65\times$ over LeWM and $2.87\text{--}9.23\times$ over LeFlow. Even CoWM-Refinement is faster than LeFlow on every platform under these standard-task settings.

\paragraph{Real-time feasibility under platform constraints.}
We consider a reference action stream at 25 Hz with one planning call every 25 actions. Real-time operation requires planning within 1,000 ms. Methods exceeding this budget on average cannot sustain the replanning rate. All three CoWM modes have measured mean latency below this budget on both resource-constrained platforms. Among the baselines, only LeFlow meets this necessary timing condition on the Orin Nano, while all exceed the budget on the Raspberry Pi 5. CoWM also achieves substantially lower cumulative planning time than LeFlow over fixed 50-step closed-loop episodes (\suppref{app:fixed50_latency}{see the closed-loop timing study}).

\subsection{Inference Budget Trade-offs}
\label{sec:budget_results}
\begin{figure*}[t]
\centering
\includegraphics[width=\textwidth]{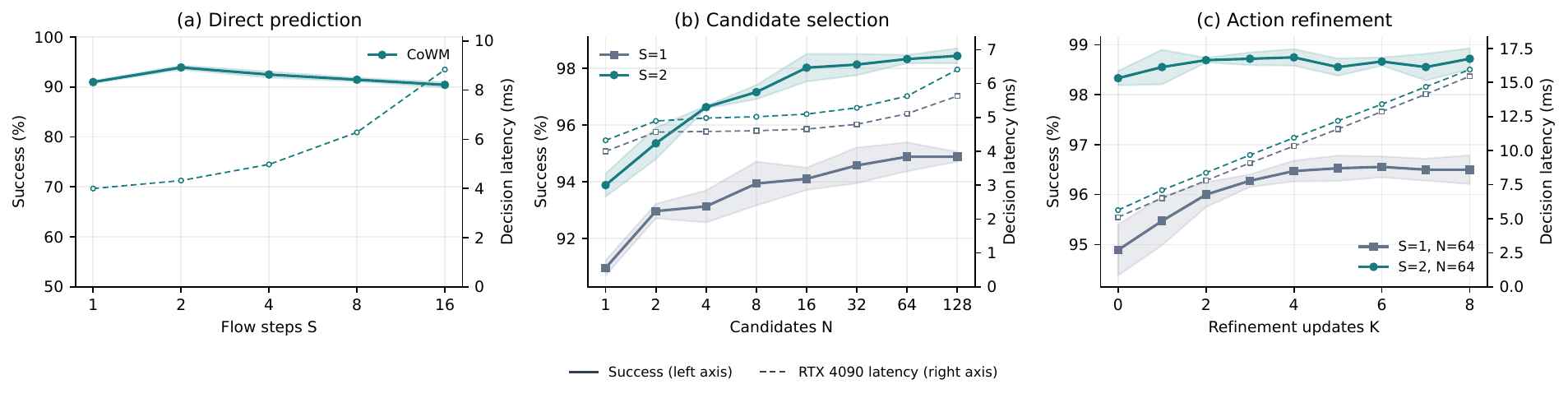}
\caption{\textbf{Success and latency under different inference budgets.} (a) Prediction: $N=1,K=0$. (b) Selection: $K=0$. (c) Refinement: $N=64$. Solid lines show mean success; shading denotes $\pm$1 SD across three training seeds. Dashed lines show RTX 4090 decision latency.}
\label{fig:snk_budget}
\end{figure*}

We vary $S$, $N$ and $K$ with checkpoints fixed on four standard tasks, using three training seeds and 300 executions per task, training seed and configuration (\cref{fig:snk_budget}).

\paragraph{Effects of inference budgets.}
Prediction peaks at $S=2$, and additional flow steps increase latency without further improving success (\cref{fig:snk_budget}a). Increasing the number of flow integration steps therefore does not necessarily improve control performance. Selection improves consistently as $N$ increases for both $S=1$ and $S=2$, with diminishing gains beyond $N=32$ (\cref{fig:snk_budget}b). At $S=2$, increasing $N$ from 32 to 128 improves success by only 0.31 percentage points. The persistent success gap between $S=1$ and $S=2$ suggests that increasing $N$ cannot fully compensate for weaker candidate proposals. Moving from $N=1$ to $N=2$ introduces future prediction for candidate scoring and thus increases latency, but evaluating candidates in parallel amortizes this cost as $N$ grows. Together, these trends favor $N=32$--$64$ as a practical success--latency trade-off. Refinement provides further gains mainly during the first few updates, with larger improvements for $S=1$ than for $S=2$ (\cref{fig:snk_budget}c), suggesting more room for local correction of weaker proposals. For $K>4$, success reaches a plateau with minor fluctuations while latency continues to increase, favoring a small refinement budget.

\paragraph{Platform-dependent budget allocation.}
Following the configuration procedure in \cref{sec:planning}, we fit the mean-latency model $\widehat T(S,N,K)$ to measurements on each target platform. Fitted to 35 configurations and evaluated across all 43, the model achieves mean absolute percentage errors of 0.42\% on the RTX 4090 and 2.72\% on the Orin Nano (\suppref{app:latency_fit}{see the latency-model appendix}). Within the profiled range, it estimates budget-feasible configurations and reveals hardware-dependent trade-offs between candidate expansion and refinement. At $S=2$, the ratio of the per-candidate cost to the per-update refinement cost is $2.74\times$ as large on the Orin Nano as on the RTX 4090, making increases in $N$ relatively more expensive on the Orin Nano.

These hardware-dependent cost differences translate into different empirical latency--success trade-offs. Our Pareto analysis compares the 43 profiled configurations. For example, Selection with $S/N/K=2/128/0$ and Refinement with $2/32/1$ attain the same observed four-task mean success of 98.44\%, but their measured latency ordering reverses across platforms. Selection is slightly faster on the RTX 4090 (6.41 versus 6.66 ms), whereas Refinement is faster on the Orin Nano (65.93 versus 92.59 ms). This cross-platform reversal is consistent across all three training seeds. Thus, the preferred configuration depends on the target platform's measured costs, even at the same observed mean success. Full latency scans, Pareto frontiers, and task-wise results appear in \suppref{app:snk_analysis}{the budget analysis}.
\subsection{Training Ablations and Model Diagnostics}
\label{sec:training_results}

\begin{table}[t]
\caption{\textbf{Training ablations.} Four-task mean success over three training seeds. Params.: maximum system parameters across tasks. Shading denotes CoWM.}
\label{tab:training_results}
\centering\footnotesize
\setlength{\tabcolsep}{2.5pt}
\renewcommand{\arraystretch}{1.1}
\begin{tabular}{
  >{\raggedright\arraybackslash}m{\dimexpr.17\columnwidth-2\tabcolsep\relax}
  >{\centering\arraybackslash}m{\dimexpr.20\columnwidth-2\tabcolsep\relax}
  >{\centering\arraybackslash}m{\dimexpr.13\columnwidth-2\tabcolsep\relax}
  >{\centering\arraybackslash}m{\dimexpr.17\columnwidth-2\tabcolsep\relax}
  >{\centering\arraybackslash}m{\dimexpr.15\columnwidth-2\tabcolsep\relax}
  >{\centering\arraybackslash}m{\dimexpr.18\columnwidth-2\tabcolsep\relax}
}
\toprule
\shortstack[l]{Shared\\modules} & \shortstack{Action-input\\coupling} & \shortstack{Params.\\(M)} &
\multicolumn{3}{@{}c@{}}{%
  \begin{tabular}[c]{
    >{\centering\arraybackslash}m{\dimexpr.17\columnwidth-2\tabcolsep\relax}
    >{\centering\arraybackslash}m{\dimexpr.15\columnwidth-2\tabcolsep\relax}
    >{\centering\arraybackslash}m{\dimexpr.18\columnwidth-2\tabcolsep\relax}
  }
  \multicolumn{3}{c}{Success (\%)} \\
  \cmidrule(lr){1-3}
  Prediction & Selection & Refinement
  \end{tabular}%
} \\
\midrule
None & No & 21.29 & 91.89 & 97.86 & 98.56 \\
ViT & No & 15.79 & 93.67 & 98.19 & \textbf{98.83} \\
ViT + DiT & No & 10.65 & 93.25 & 98.25 & 98.75 \\
\rowcolor{cowmshade}
ViT + DiT & Yes & 10.65 & \textbf{93.89} & \textbf{98.33} & 98.81 \\
\bottomrule
\end{tabular}

\end{table}

\paragraph{Training ablations.}
We study the effects of CoWM's parameter-sharing and action-input coupling (\cref{tab:training_results}). \mbox{Sharing} the ViT removes 5.5M parameters while improving all three inference modes. Sharing the DiT further reduces the model to 10.65M parameters, with small changes in success. Adding estimated-action inputs then improves all three modes, recovering the Prediction performance. Among the four configurations, CoWM thus achieves the highest \mbox{Prediction} and Selection success and near-best Refinement at the smallest parameter count.

To further examine the role of action-input coupling and the interaction between action generation and evaluation, we analyze action-input gradients and actor--scorer swaps in \suppref{app:coupling_ablations,app:actor_scorer}{the training analysis}. Allowing action-input gradients raises mean Prediction success but lowers mean Selection success, supporting our stop-gradient default. The actor--scorer swaps further reveal that actor rankings depend on the scorer, indicating that action generation and future evaluation are interdependent. Under matched actor--scorer evaluation, CoWM achieves the highest success rate (98.33\%) among the six matched pairs.

\paragraph{Candidate scoring.}
\label{sec:physical}
To examine whether CoWM can select effective actions, we generate fixed pools of 64 action sequences for 300 states per task and evaluate each pool with all scorers. Physical regret measures the selected trajectory's excess task-specific goal error over the best trajectory in the same pool, averaged across horizons. Compared with uniform random selection, CoWM reduces mean regret by approximately 84\%, 82\%, 87\% and 84\% on TwoRoom, PushT, Reacher and Cube-Single, respectively, and achieves the lowest mean on all four tasks (\suppref{tab:ranking_complete}{see the common-pool ranking results}). These results support CoWM's ability to select useful action candidates.

\paragraph{Physical-state readouts.}
Following LeWM~\cite{maes2026lewm}, we fit linear and MLP readouts to recover physical states from frozen observed and predicted latents of CoWM and LeWM. CoWM achieves lower mean standardized MSE across probed attributes with linear readouts on PushT, Reacher, Cube-Single and Scene, and with MLP readouts on the latter three tasks. These trends hold for both observed and predicted latents. Both readout types also recover PushT agent position and block positions in Cube-Single and Scene more accurately (\suppref{app:complete_probes}{the physical-state readout analysis}). Since these quantities directly enter task success criteria, the readout results and the shared-encoder ablation suggest that joint action--future training helps retain control-relevant physical information in visual representations.
\section{Conclusion}
\label{sec:conclusion}
CoWM unifies goal-conditioned action generation and parallel future prediction in a lightweight action-coherent model. Its budget-adaptive inference framework supports direct execution, candidate selection, and bounded refinement within a single checkpoint per task, enabling flexible planning under different computational budgets without retraining. Experiments demonstrate strong control performance with fewer parameters and reveal diminishing returns and hardware-dependent trade-offs between candidate evaluation and action refinement. Future work will explore more reliable goal scoring and ways to obtain greater control gains from additional computation.

\clearpage
\section*{LLM Usage Statement}
OpenAI Codex (GPT-6.1 and GPT-6) and ChatGPT (GPT-6) assisted with manuscript editing, source-code review, experiment-record auditing, and preparation of tables, plotting code, and vector diagrams. GPT Image assisted with earlier conceptual-figure drafts. The final method diagram embeds recorded dataset observations; numerical tables and empirical plots use recorded experiment outputs.
{\small\bibliographystyle{ieeenat_fullname}\bibliography{references}}

\onecolumn
\section*{Supplementary Material}
\appendix
\noindent\textbf{Appendix guide.}

\noindent\textbf{Inference and deployment.} Appendices~\ref{app:snk_analysis}--\ref{app:device_latency} cover fitted costs, latency--success trade-offs, device timing protocols, fixed 50-step closed-loop latency, and Raspberry Pi 5 acceleration.

\noindent\textbf{Training controls and diagnostics.} Appendix~\ref{app:coupling} analyzes parameter sharing, action-input gradients, and actor--scorer pairing. Appendix~\ref{app:candidates} covers ranking, latent readouts, and Scene diagnostics.

\noindent\textbf{Implementation and evaluation.} Appendix~\ref{app:architecture} provides model architecture, training details, evaluation protocols, CoWM inference and refinement, official baseline configurations, and additional standard-task comparisons.

\section{Latency Modeling and Pareto Frontiers}
\label{app:snk_analysis}

\subsection{Modeling and fitting \texorpdfstring{$\widehat T(S,N,K)$}{T(S,N,K)}}
\label{app:latency_fit}
Following the latency-budget configuration procedure in \mainref{sec:planning}{the budget-adaptive inference section}, we model mean complete-call decision latency as a piecewise function of $(S,N,K)$ across the three inference modes. Let $q=\mathbf 1_{\{N>1\}}$ and $z=\mathbf 1_{\{N>1,\,K>0\}}$ indicate whether candidate scoring and action refinement are active. The latency model is
\begin{equation}
\begin{aligned}
\widehat T(S,N,K)={}&(1-q)(p_0+p_1S)\\
&+q\bigl[b_0+b_1N+S(a_0+a_1N)\bigr]\\
&+z(u+rK).
\end{aligned}
\label{eq:fitted_budget_latency}
\end{equation}
Prediction incurs a fixed overhead $p_0$ and a cost $p_1$ per flow step. When scoring is active, $b_0+b_1N$ captures encoding, scoring, and interface overhead, while $a_0+a_1N$ gives the effective cost of each flow step at batch size $N$. Refinement adds a one-time setup cost $u$ and an incremental cost $r$ per gradient update.

We use 43 configurations on each platform (RTX 4090 and Jetson Orin Nano), averaged across the four standard tasks and three training seeds under Appendix~\ref{app:timing_protocol}, for fitting and holdout evaluation: 35 configurations are used to fit \cref{eq:fitted_budget_latency}, and eight cross settings ($S\in\{1,2\}$, $N\in\{16,32\}$, $K\in\{1,4\}$) are held out. Specifically, the 35 fitting configurations consist of Prediction ($S\in\{1,2,4,8,16\}$, least squares), Selection ($S\in\{1,2\}$, $N\in\{2,4,8,16,32,64,128\}$, least squares), and Refinement ($N=64$, $S\in\{1,2\}$, $K=1,\ldots,8$, fitting $u,r\geq0$ by nonnegative least squares to the latency increase over measured Selection at the same $(S,N)$). Table~\ref{tab:latency_fit_coefficients} reports the fitted coefficients, and Figure~\ref{fig:budget_latency_fit} compares the fitted curves against measured calibration means.

\begin{apptable}
\caption{\textbf{Fitted complete-call latency coefficients (ms).} Coefficients of \cref{eq:fitted_budget_latency} fitted across the four standard tasks and three training seeds on each platform, yielding decision latency in ms.}
\label{tab:latency_fit_coefficients}
\centering\small
\setlength{\tabcolsep}{5.0pt}
\renewcommand{\arraystretch}{1.12}
\begin{tabular}{@{}lrr@{\hspace{\tabcolsep}}p{4pt}@{\hspace{\tabcolsep}}rrrr@{\hspace{\tabcolsep}}p{4pt}@{\hspace{\tabcolsep}}rr@{}}
\toprule
 & \multicolumn{2}{c}{Prediction} & & \multicolumn{4}{c}{Selection} & & \multicolumn{2}{c}{Refinement} \\
\cmidrule(lr){2-3}\cmidrule(lr){5-8}\cmidrule(l){10-11}
Platform & \multicolumn{1}{c}{$p_0$} & \multicolumn{1}{c}{$p_1$} & & \multicolumn{1}{c}{$b_0$} & \multicolumn{1}{c}{$b_1$} & \multicolumn{1}{c}{$a_0$} & \multicolumn{1}{c}{$a_1$} & & \multicolumn{1}{c}{$u$} & \multicolumn{1}{c}{$r$} \\
\midrule
RTX 4090 & 3.68302 & 0.32278 & & 4.17252 & 0.00542 & 0.36711 & 0.00313 & & 0.18522 & 1.26687 \\
Orin Nano & 33.47448 & 2.57701 & & 34.09799 & 0.17141 & 3.84083 & 0.10801 & & 0.00000 & 15.31699 \\
\bottomrule
\end{tabular}
\end{apptable}

Evaluated across all 43 configurations, \cref{eq:fitted_budget_latency} achieves overall MAPEs of 0.42\% on the RTX 4090 and 2.72\% on the Orin Nano, matching \mainref{sec:budget_results}{the budget trade-off section}.

\begin{appfigure}
\centering
\includegraphics[width=0.85\linewidth]{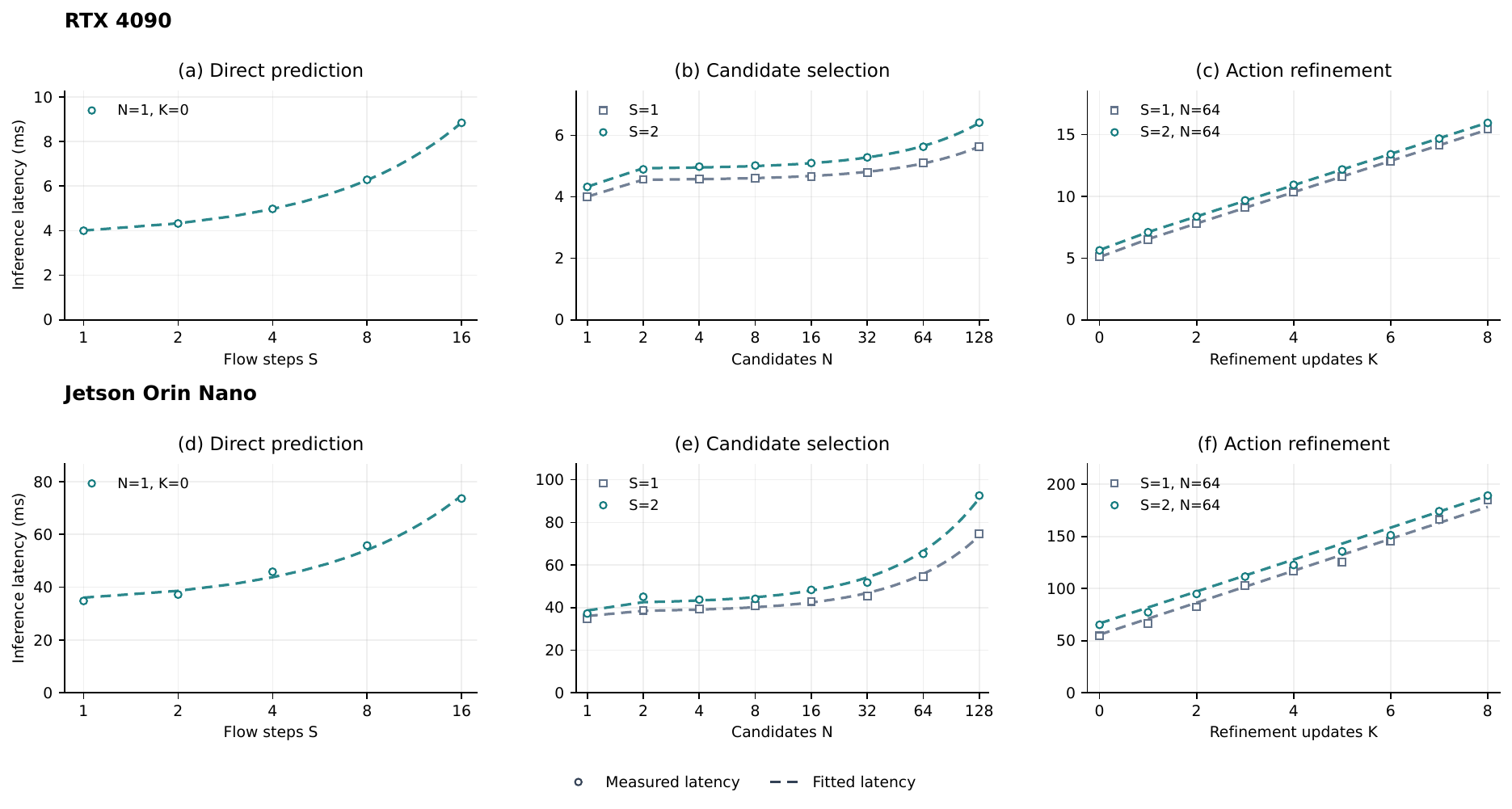}
\caption{\textbf{Measured and fitted latency.} Rows show the two platforms. Columns vary $S$ for Prediction, $N$ for Selection, and $K$ for Refinement at $N=64$. Markers show measured calibration means, and dashed lines show \cref{eq:fitted_budget_latency}.}
\label{fig:budget_latency_fit}
\end{appfigure}

When scoring is active, adding one candidate costs $b_1+Sa_1$, so $(b_1+Sa_1)/r$ expresses the relative cost of one extra candidate in units of a single refinement update. Under a target mean-latency budget $B$, \cref{eq:fitted_budget_latency} first screens configurations $c=(S,N,K)$ satisfying $\widehat T(c)\leq B$ for profiling. Given a profiled candidate set $\mathcal C$ with evaluated success rates and at least one feasible configuration, the selected configuration is
\begin{equation}
 \hat c(B)=\operatorname*{arg\,max}_{c\in\mathcal C:\,\bar L(c)\le B}
 \widehat Q_{\rm eval}(c),
 \label{eq:budget_selection}
\end{equation}
where $\bar L(c)$ is the measured mean complete-call latency on the target platform and $\widehat Q_{\rm eval}(c)$ is the observed success rate.

\subsection{Latency--success Pareto frontiers}
\label{sec:latency_success_pareto}
We next examine the empirical latency--success Pareto frontiers induced by \cref{eq:budget_selection} across the 43 profiled configurations. Closed-loop success is evaluated using the standard-task main-table goal costs, refinement step size, and RMS radius (Table~\ref{tab:settings}), following the cohorts and seed aggregation in Appendix~\ref{app:tasks_cohorts_statistics}. Sweeping the latency budget $B$ in \cref{eq:budget_selection} yields the platform-specific Pareto frontiers in Figure~\ref{fig:latency_success_pareto}, using the same simulator success estimates for both platforms.

\begin{appfigure}
\centering
\includegraphics[width=0.9\linewidth]{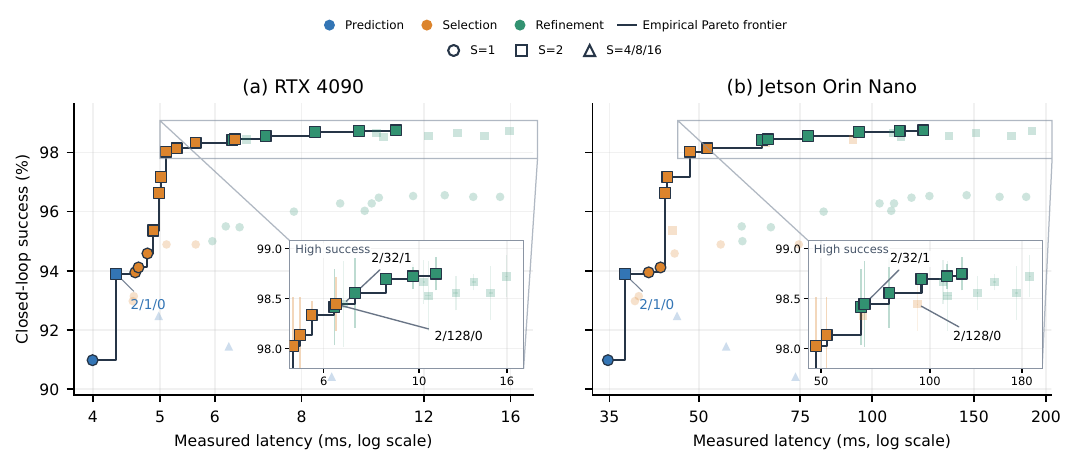}
\caption{\textbf{Measured latency--success Pareto frontiers.} Each point is a four-task mean over three training seeds. Colors denote inference modes, marker shapes denote $S$, and labels give $S/N/K$. Faint points are dominated, and dark steps show the empirical frontiers. Insets enlarge the high-success region. Error bars in the insets show $\pm 1$ sample SD across training-seed means.}
\label{fig:latency_success_pareto}
\end{appfigure}

Selection ($S/N/K=2/128/0$) and Refinement ($2/32/1$) each succeed in 3,544 of 3,600 executions (98.44\%), with paired latency differences (Selection minus Refinement, mean $\pm$ training-seed SD) of $-0.250\pm0.041$\,ms on the RTX 4090 and $26.660\pm0.552$\,ms on the Orin Nano. At the same four-task success rate, Selection lies on the RTX 4090 frontier, whereas Refinement lies on the Orin Nano frontier. All four low-$N$ cross settings at $K=4$ are dominated on both platforms. Figure~\ref{fig:pareto_per_task} disaggregates these frontiers by task, and Figure~\ref{fig:budget_jetson} provides the corresponding Orin Nano budget scans alongside \mainref{fig:snk_budget}{the RTX 4090 budget-response figure}.

\begin{appfigure}
\centering
\includegraphics[width=0.9\linewidth]{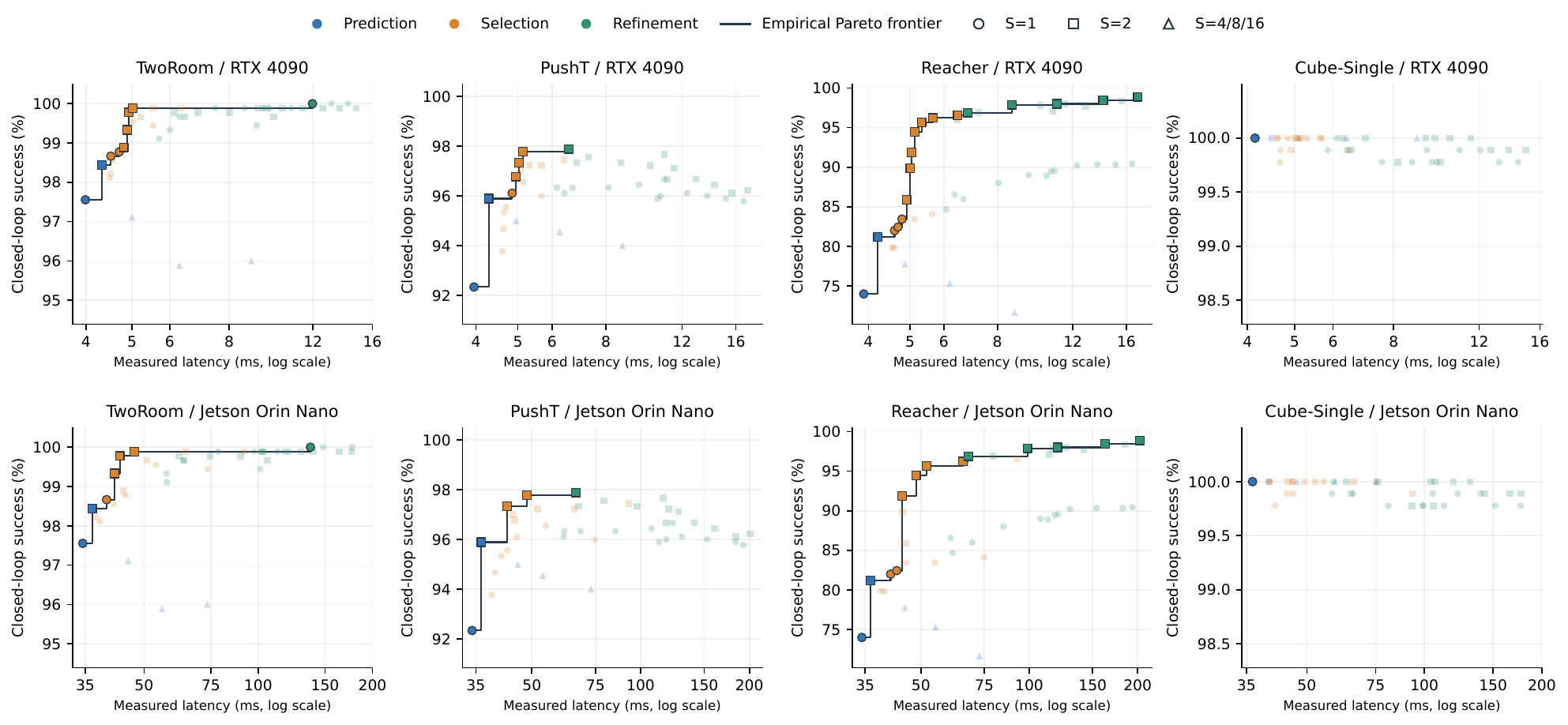}
\caption{\textbf{Task-wise latency--success Pareto frontiers.} Computed over the same 43 configurations and training seeds as Figure~\ref{fig:latency_success_pareto}.}
\label{fig:pareto_per_task}
\end{appfigure}

\begin{appfigure}
\centering
\includegraphics[width=0.9\linewidth]{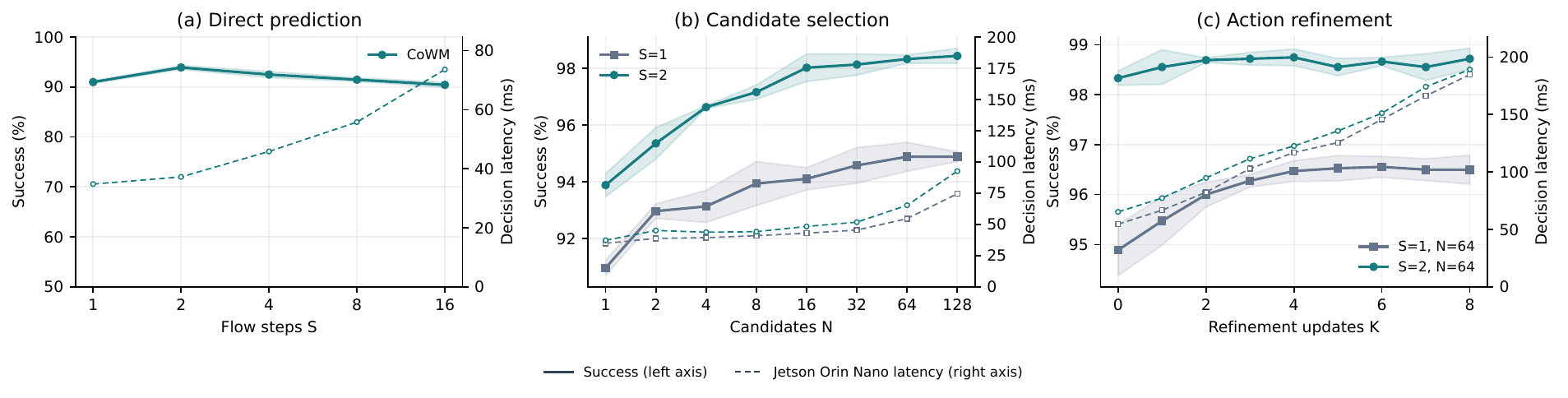}
\caption{\textbf{Budget scans on Orin Nano.} The simulator success curves match \mainref{fig:snk_budget}{the budget-response figure}. Dashed curves show measured complete-call latency on Orin Nano.}
\label{fig:budget_jetson}
\end{appfigure}

\section{Cross-Platform Deployment and Latency Measurement}
\label{app:device_latency}

\subsection{Measurement protocol}
\label{app:timing_protocol}
All latency benchmarks time complete observation-to-action decisions (preprocessing, encoding, and planning) with batch size one and one CPU thread, using FP32 unless noted otherwise. The standard schedule uses ten warm-ups followed by 50 frozen inputs repeated five times. GPU benchmarks, including the budget sweeps in Appendix~\ref{app:snk_analysis}, use CUDA Graph, while the Raspberry Pi 5 runs standard PyTorch on CPU by default.

The four-platform comparison in \mainref{tab:device_latency}{the decision-latency table} evaluates each method's main-table checkpoints and settings (Appendix~\ref{app:cowm_inference}) on an RTX 4090 desktop (i7-13700), an RTX 3060 laptop (i7-12700H), a Jetson Orin Nano (15\,W), and a Raspberry Pi 5 CPU, weighting the four standard tasks equally. On the Raspberry Pi 5, the four asterisked methods (Fast-LeWM, Fast-LeWM-SC, Sub-JEPA, and LeWM) exceed 20\,s per call and use ten timed calls per task after the usual ten warm-ups.

\subsection{Fixed 50-step closed-loop latency}
\label{app:fixed50_latency}
To measure total planning overhead over full rollouts, every episode executes all 50 steps without early termination, and Table~\ref{tab:fixed50_latency} reports the cumulative time of both planning calls. Across both the RTX 4090 and Orin Nano, all three CoWM modes incur substantially lower cumulative planning time than LeFlow and the CEM-based baselines.

\begin{apptable}
\caption{\textbf{Cumulative planning time over 50-step closed-loop episodes (ms).} Mean planning time per episode across the four standard tasks (50 episodes per task on RTX 4090 and 10 on Orin Nano).}
\label{tab:fixed50_latency}
\centering\small
\setlength{\tabcolsep}{14pt}
\renewcommand{\arraystretch}{1.12}
\begin{tabular}{@{}lcc@{}}
\toprule
Method & RTX 4090 & Orin Nano \\
\midrule
\cowmp & \phantom{00}9.85 & \phantom{00,}110.49 \\
\cowms & \phantom{0}12.74 & \phantom{00,}182.09 \\
\cowmr & \phantom{0}19.28 & \phantom{00,}231.95 \\
\midrule
LeFlow & \phantom{0}34.20 & \phantom{00,}702.79 \\
Fast-LeWM & 223.86 & \phantom{0}3,593.09 \\
Fast-LeWM-SC & 361.73 & \phantom{0}6,813.33 \\
Sub-JEPA & 771.80 & 22,235.39 \\
LeWM & 783.94 & 22,262.45 \\
\bottomrule
\end{tabular}
\end{apptable}

\subsection{Raspberry Pi 5 acceleration}
\label{app:pi5_encoder}
In this subsection, we study whether CoWM can be accelerated further on the Raspberry Pi 5 while maintaining closed-loop success, using LeFlow as a comparison baseline. To identify the main bottleneck under default PyTorch FP32, Table~\ref{tab:pi5_cowm_stage_latency} profiles CoWM's stage-wise latency on TwoRoom. In Prediction ($N=1$), the ViT encoder and projector take 290.99\,ms (88\% of the 331.89\,ms total), whereas action generation takes only 34.34\,ms. In Selection and Refinement, visual encoding still accounts for 40\% and 36\% of total latency, while the DiT planning stages account for 59\% and 63\%, respectively. Visual encoding is therefore the primary bottleneck in Prediction and a major cost across all modes, while the low action-generation cost at $N=1$ leaves substantial room for further end-to-end speedup with lighter visual backbones in future work.

\begin{apptable}
\caption{\textbf{Stage-wise CoWM decision latency on Raspberry Pi 5 (ms).} Each mode is profiled on one decision for the first frozen TwoRoom input, using single-threaded PyTorch FP32 at native $224\times224$ resolution. Stage times exclude nested calls, and dashes mark unused stages. Other includes preprocessing and uninstrumented overhead. End-to-end totals are measured directly and rounded independently. Table~\ref{tab:pi5_b2_acceleration} reports the separate 250-call means.}
\label{tab:pi5_cowm_stage_latency}
\centering\small
\setlength{\tabcolsep}{12pt}
\renewcommand{\arraystretch}{1.12}
\begin{tabular}{@{}lrrr@{}}
\toprule
Stage & Prediction & Selection & Refinement \\
\midrule
ViT encoder and projector & 290.99 & 286.36 & 285.26 \\
Action generation & 34.34 & 241.27 & 236.50 \\
Candidate scoring & \textemdash & 179.12 & 176.27 \\
Gradient refinement & \textemdash & \textemdash & 87.95 \\
Other & 6.56 & 6.00 & 7.11 \\
\midrule
\textbf{End-to-end total} & \textbf{331.89} & \textbf{712.75} & \textbf{793.08} \\
\bottomrule
\end{tabular}
\end{apptable}

We therefore accelerate the visual encoder and projector with OpenVINO FP16 and XNNPACK W8A8, keeping planning in FP32 and inputs at their native resolution. As shown in Tables~\ref{tab:pi5_b2_acceleration} and~\ref{tab:pi5_b2_success}, OpenVINO FP16 delivers a clear speedup for CoWM while preserving closed-loop success. On TwoRoom, it lowers decision latency by over 100\,ms per call across all three modes (108--112\,ms, or 13\%--33\%), with four-task mean success changing by at most 0.50 percentage points relative to the on-device PyTorch FP32 baseline. XNNPACK W8A8 yields smaller latency reductions for CoWM (80--83\,ms per call), also within 0.50 percentage points of the baseline success. By contrast, because LeFlow's 6.8\,s call is dominated by planning, both visual runtimes cut its total latency by under 2.5\%, and XNNPACK W8A8 lowers its four-task mean success by 1.84 percentage points.

\begin{apptable}
\caption{\textbf{Raspberry Pi 5 decision latency on TwoRoom (ms).} Mean latency across 250 timed calls under the single-threaded timing protocol in Appendix~\ref{app:timing_protocol}, accelerating only the visual encoder and projector while keeping planning in FP32 at native $224\times224$ resolution.}
\label{tab:pi5_b2_acceleration}
\centering\small
\setlength{\tabcolsep}{8pt}
\renewcommand{\arraystretch}{1.12}
\begin{tabular}{@{}l>{\centering\arraybackslash}p{6.4em}>{\centering\arraybackslash}p{6.4em}>{\centering\arraybackslash}p{6.4em}@{\hspace{\tabcolsep}}p{6pt}@{\hspace{\tabcolsep}}>{\centering\arraybackslash}p{6.4em}@{}}
\toprule
 & \multicolumn{3}{c}{CoWM} & & \\
\cmidrule(lr){2-4}
Visual runtime & Prediction & Selection & Refinement & & LeFlow \\
\midrule
PyTorch FP32 & 337.89 & 736.76 & 832.29 & & 6,802.28 \\
OpenVINO FP16 & 226.19 & 628.33 & 721.46 & & 6,707.38 \\
XNNPACK W8A8 & 258.05 & 657.04 & 749.11 & & 6,642.77 \\
\bottomrule
\end{tabular}
\end{apptable}

\begin{apptable}
\caption{\textbf{Raspberry Pi 5 closed-loop success (\%).} Four-task macro mean$\pm$sample SD over six evaluation seeds on the frozen main-table cohorts (Appendix~\ref{app:tasks_cohorts_statistics}) using identical planner settings across visual runtimes. All three runtimes are evaluated directly on the Raspberry Pi 5 CPU (batch size 1) with shared per-episode random seeds, so PyTorch FP32 serves as a matched on-device baseline rather than repeating the GPU main-table results.}
\label{tab:pi5_b2_success}
\centering\small
\setlength{\tabcolsep}{8pt}
\renewcommand{\arraystretch}{1.12}
\begin{tabular}{@{}l>{\centering\arraybackslash}p{6.4em}>{\centering\arraybackslash}p{6.4em}>{\centering\arraybackslash}p{6.4em}@{\hspace{\tabcolsep}}p{6pt}@{\hspace{\tabcolsep}}>{\centering\arraybackslash}p{6.4em}@{}}
\toprule
 & \multicolumn{3}{c}{CoWM} & & \\
\cmidrule(lr){2-4}
Visual runtime & Prediction & Selection & Refinement & & LeFlow \\
\midrule
PyTorch FP32 & \sr{93.67}{2.23} & \sr{98.50}{0.71} & \sr{99.17}{0.41} & & \sr{97.17}{0.88} \\
OpenVINO FP16 & \sr{93.17}{2.11} & \sr{98.50}{0.63} & \sr{99.25}{0.42} & & \sr{96.83}{1.25} \\
XNNPACK W8A8 & \sr{93.50}{2.70} & \sr{98.33}{0.75} & \sr{98.67}{0.93} & & \sr{95.33}{1.60} \\
\bottomrule
\end{tabular}
\end{apptable}

\section{Training Coupling and Actor--Scorer Ablations}
\label{app:coupling}

\subsection{Parameter coupling and action-input feedback}
\label{app:parameter_coupling}
\label{app:action_gradient}
To align with \mainref{tab:training_results}{the training-ablation table}, we denote the action-generation branch as the \emph{actor} and the future-prediction branch as the \emph{predictor} (or \emph{scorer} during candidate selection), and abbreviate action-input coupling (\mainref{eq:action_mixture}{the action-input mixture}) as AIC. Table~\ref{tab:coupling_variants} summarizes all six training variants analyzed in this appendix: the four rows of \mainref{tab:training_results}{the training-ablation table} (\emph{Separate}, \emph{Shared ViT}, \emph{CoWM w/o AIC}, and \emph{CoWM}) and two action-gradient controls (\emph{CoWM w/ $\gamma{=}0.25$} and \emph{CoWM w/ $\gamma{=}1$}).

\begin{apptable}
\caption{\textbf{Summary of training-coupling variants.} The first four rows correspond in order to the four rows of \mainref{tab:training_results}{the training-ablation table}. Params.: maximum system parameters (M) across the four standard tasks. Shading denotes default CoWM.}
\label{tab:coupling_variants}
\centering\small
\setlength{\tabcolsep}{10pt}
\renewcommand{\arraystretch}{1.15}
\begin{tabular}{lcccr}
\toprule
Variant & \begin{tabular}[c]{@{}c@{}}Shared\\[-1pt]modules\end{tabular} & \begin{tabular}[c]{@{}c@{}}Action-input\\[-1pt]coupling (AIC)\end{tabular} & \begin{tabular}[c]{@{}c@{}}Action-input\\[-1pt]grad ($\gamma$)\end{tabular} & \multicolumn{1}{c}{\begin{tabular}[c]{@{}c@{}}Params.\\[-1pt](M)\end{tabular}} \\
\midrule
Separate & None & No & \textemdash & 21.29 \\
Shared ViT & ViT & No & \textemdash & 15.79 \\
CoWM w/o AIC & ViT + DiT & No & \textemdash & 10.65 \\
\rowcolor{cowmshade}
CoWM & ViT + DiT & Yes & $0$ ($\operatorname{sg}$) & 10.65 \\
\specialrule{\lightrulewidth}{0pt}{\belowrulesep}
\multicolumn{5}{l}{\textit{Action-gradient controls}} \\
\addlinespace[2pt]
CoWM w/ $\gamma{=}0.25$ & ViT + DiT & Yes & $0.25$ & 10.65 \\
CoWM w/ $\gamma{=}1$ & ViT + DiT & Yes & $1$ & 10.65 \\
\bottomrule
\end{tabular}
\end{apptable}

\paragraph{Parameter sharing.}
\emph{Separate} trains the actor and predictor independently, each with its own ViT, projector, and DiT, with the predictor trained only on recorded actions. \emph{Shared ViT} shares only the ViT encoder while keeping separate projectors, DiTs, and branch objectives. \emph{CoWM w/o AIC} uses the same shared ViT, projector, and DiT as \emph{CoWM}, while still training the predictor only on recorded actions.

\paragraph{Action inputs and gradients.}
For the estimated-action branch ($m=1$) of \mainref{eq:action_mixture}{the action-input mixture}, write the weighted future loss as
\[
 \ell_{\rm fut}=\omega_1(\tau)\operatorname{mse}(F_\theta(z_0,\tilde{\mathbf a}),\mathbf z_{1:H}),
\]
with $\omega_1$ defined in Appendix~\ref{app:training_recipe}. To study the effect of allowing future-prediction gradients to backpropagate through the action estimates $\tilde{\mathbf a}$, we parameterize the gradient with respect to the shared DiT parameters $\theta_{\rm sh}$ by a scaling factor $\gamma\in\{0,0.25,1\}$:
\begin{equation}
 \nabla_{\theta_{\rm sh}}\ell_{\rm fut}
 =\left.\nabla_{\theta_{\rm sh}}\ell_{\rm fut}\right|_{\tilde{\mathbf a}}
 +\gamma\left(\frac{\partial\tilde{\mathbf a}}{\partial\theta_{\rm sh}}\right)^{\!\top}
 \nabla_{\tilde{\mathbf a}}\ell_{\rm fut}.
 \label{eq:gradient_routes}
\end{equation}
\emph{CoWM} uses $\gamma=0$ (the stop-gradient operator $\operatorname{sg}(\tilde{\mathbf a})$), keeping only the first term, which holds the action estimate fixed. The two action-gradient controls, \emph{CoWM w/ $\gamma{=}0.25$} and \emph{CoWM w/ $\gamma{=}1$}, include the second term passing through the actor scaled by $0.25$ and $1$, respectively ($\gamma=1$ removes $\operatorname{sg}$ entirely). For recorded inputs ($m=0$), only the direct gradient applies.

\subsection{Training-coupling ablations}
\label{app:coupling_ablations}
\begin{apptable}
\caption{\textbf{Training-coupling ablations.} Success (\%) is mean$\pm$sample SD across three training seeds (Appendix~\ref{app:tasks_cohorts_statistics}). P, S, and R denote Prediction, Selection, and Refinement. Shading denotes default CoWM.}
\label{tab:coupling_complete}
\centering\small
\setlength{\tabcolsep}{7pt}
\renewcommand{\arraystretch}{1.08}
\begin{tabular}{lcrrrrr}
\toprule
Variant & Mode & \multicolumn{1}{c}{TwoRoom} & \multicolumn{1}{c}{PushT} & \multicolumn{1}{c}{Reacher} & \multicolumn{1}{c}{Cube-Single} & \multicolumn{1}{c}{Mean} \\
\midrule
\multirow{3}{*}{Separate} & P & \sr{93.22}{1.90} & \sr{94.22}{1.35} & \sr{80.11}{1.26} & \sr{100.00}{0.00} & \sr{91.89}{0.55} \\
 & S & \sr{98.11}{0.51} & \sr{97.67}{0.00} & \sr{95.67}{0.58} & \sr{100.00}{0.00} & \sr{97.86}{0.25} \\
 & R & \sr{98.22}{0.69} & \sr{97.89}{0.69} & \sr{98.11}{0.51} & \sr{100.00}{0.00} & \sr{98.56}{0.10} \\
\addlinespace[4pt]
\multirow{3}{*}{Shared ViT} & P & \sr{98.44}{0.19} & \sr{96.00}{1.53} & \sr{80.22}{1.17} & \sr{100.00}{0.00} & \sr{93.67}{0.63} \\
 & S & \sr{99.67}{0.33} & \sr{97.44}{0.69} & \sr{95.67}{1.15} & \sr{100.00}{0.00} & \sr{98.19}{0.05} \\
 & R & \sr{99.78}{0.38} & \sr{97.56}{0.51} & \sr{98.00}{0.00} & \sr{100.00}{0.00} & \sr{98.83}{0.22} \\
\addlinespace[4pt]
\multirow{3}{*}{CoWM w/o AIC} & P & \sr{98.33}{0.67} & \sr{94.67}{0.58} & \sr{80.00}{1.00} & \sr{100.00}{0.00} & \sr{93.25}{0.33} \\
 & S & \sr{99.89}{0.19} & \sr{97.22}{0.51} & \sr{95.89}{0.77} & \sr{100.00}{0.00} & \sr{98.25}{0.17} \\
 & R & \sr{99.89}{0.19} & \sr{97.00}{0.33} & \sr{98.11}{0.51} & \sr{100.00}{0.00} & \sr{98.75}{0.17} \\
\addlinespace[4pt]
\rowcolor{cowmshade}
 & P & \sr{98.44}{0.51} & \sr{95.89}{0.51} & \sr{81.22}{2.17} & \sr{100.00}{0.00} & \sr{93.89}{0.41} \\
\rowcolor{cowmshade}
 & S & \sr{99.89}{0.19} & \sr{97.22}{0.38} & \sr{96.22}{0.69} & \sr{100.00}{0.00} & \sr{98.33}{0.14} \\
\rowcolor{cowmshade}
\multirow{-3}{*}{CoWM} & R & \sr{99.89}{0.19} & \sr{97.56}{0.38} & \sr{97.78}{0.84} & \sr{100.00}{0.00} & \sr{98.81}{0.17} \\
\specialrule{\lightrulewidth}{0pt}{\belowrulesep}
\multicolumn{7}{l}{\textit{Action-gradient controls}} \\
\addlinespace[2pt]
\multirow{3}{*}{CoWM w/ $\gamma{=}0.25$} & P & \sr{98.67}{0.00} & \sr{96.33}{0.67} & \sr{81.11}{1.35} & \sr{100.00}{0.00} & \sr{94.03}{0.46} \\
 & S & \sr{100.00}{0.00} & \sr{97.11}{1.07} & \sr{95.44}{1.02} & \sr{100.00}{0.00} & \sr{98.14}{0.05} \\
 & R & \sr{100.00}{0.00} & \sr{97.11}{1.07} & \sr{98.00}{0.58} & \sr{99.89}{0.19} & \sr{98.75}{0.33} \\
\addlinespace[4pt]
\multirow{3}{*}{CoWM w/ $\gamma{=}1$} & P & \sr{98.22}{0.19} & \sr{96.44}{0.84} & \sr{82.89}{0.69} & \sr{100.00}{0.00} & \sr{94.39}{0.21} \\
 & S & \sr{99.56}{0.19} & \sr{97.22}{0.51} & \sr{94.78}{0.69} & \sr{100.00}{0.00} & \sr{97.89}{0.10} \\
 & R & \sr{99.67}{0.00} & \sr{97.33}{0.67} & \sr{98.44}{0.38} & \sr{99.78}{0.19} & \sr{98.81}{0.05} \\
\bottomrule
\end{tabular}

\end{apptable}

\emph{Shared ViT} improves Prediction most on TwoRoom (+5.22 percentage points over \emph{Separate}). Across the action-gradient controls ($\gamma=0,0.25,1$), mean Prediction increases monotonically from 93.89\% (\emph{CoWM}) to 94.03\% (\emph{CoWM w/ $\gamma{=}0.25$}) and 94.39\% (\emph{CoWM w/ $\gamma{=}1$}, +0.50 points over \emph{CoWM}), whereas mean Selection decreases monotonically from 98.33\% to 98.14\% and 97.89\% ($-0.44$ points relative to \emph{CoWM}). Reacher exhibits the largest shifts between \emph{CoWM} and \emph{CoWM w/ $\gamma{=}1$} in both modes (+1.67 and $-1.44$ points). Refinement means remain close across all three settings (98.81\%, 98.75\%, and 98.81\%).

\subsection{Actor--scorer pairing}
\label{app:actor_scorer}
\begin{apptable}
\caption{\textbf{Actor--scorer swaps (6$\times$6).} Entries show four-task mean Selection success (\%) $\pm$ training-seed SD across all six variants in Table~\ref{tab:coupling_variants}. Margins average the six displayed rows or columns. Shading marks the six matched pairs. The \emph{Separate}, \emph{CoWM w/o AIC}, and \emph{CoWM} diagonals retain their independent cross-evaluation PushT runs, where simulator reset sensitivity accounts for the up to 0.03 percentage-point (1/3,600 episodes) difference from Table~\ref{tab:coupling_complete}. Underlining marks the best matched pair, and bold marks the best pairing overall and the highest actor and scorer means.}
\label{tab:actor_scorer_complete}
\centering\small
\setlength{\tabcolsep}{5pt}
\renewcommand{\arraystretch}{1.18}
\begin{tabular}{@{}lcccccc@{\hspace{\tabcolsep}}p{4pt}@{\hspace{\tabcolsep}}r@{}}
\toprule
 & \multicolumn{6}{c}{Scorer} & & \\
\cmidrule(lr){2-7}
Actor & Separate & Shared ViT & \begin{tabular}[c]{@{}c@{}}CoWM\\[-1pt]w/o AIC\end{tabular} & CoWM & \begin{tabular}[c]{@{}c@{}}CoWM\\[-1pt]w/ $\gamma{=}0.25$\end{tabular} & \begin{tabular}[c]{@{}c@{}}CoWM\\[-1pt]w/ $\gamma{=}1$\end{tabular} & & \multicolumn{1}{c}{Mean} \\
\midrule
Separate & \cellcolor{cowmshade}\sr{97.83}{0.25} & \sr{97.75}{0.51} & \sr{97.89}{0.13} & \sr{97.86}{0.79} & \sr{97.83}{0.58} & \sr{97.86}{0.46} & & $97.84$ \\
Shared ViT & \sr{98.22}{0.41} & \cellcolor{cowmshade}\sr{98.19}{0.05} & \sr{98.25}{0.22} & \sr{97.97}{0.50} & \sr{98.03}{0.29} & \sr{98.17}{0.14} & & $98.14$ \\
CoWM w/o AIC & \sr{98.47}{0.10} & \sr{98.33}{0.17} & \cellcolor{cowmshade}\sr{98.22}{0.17} & \sr{98.31}{0.13} & \srb{98.69}{0.05} & \sr{98.31}{0.21} & & $\mathbf{98.39}$ \\
CoWM & \sr{98.33}{0.50} & \sr{98.14}{0.17} & \sr{98.22}{0.24} & \cellcolor{cowmshade}$\underline{98.33}\,\pm\,0.14$ & \sr{98.47}{0.13} & \sr{98.28}{0.05} & & $98.30$ \\
CoWM w/ $\gamma{=}0.25$ & \sr{98.53}{0.05} & \sr{98.42}{0.25} & \sr{98.03}{0.17} & \sr{98.17}{0.17} & \cellcolor{cowmshade}\sr{98.14}{0.05} & \sr{98.25}{0.08} & & $98.25$ \\
CoWM w/ $\gamma{=}1$ & \sr{98.53}{0.53} & \sr{98.42}{0.22} & \sr{98.33}{0.17} & \sr{98.08}{0.08} & \sr{98.31}{0.13} & \cellcolor{cowmshade}\sr{97.89}{0.10} & & $98.26$ \\
\midrule
Mean & $\mathbf{98.32}$ & $98.21$ & $98.16$ & $98.12$ & $98.25$ & $98.12$ & & $98.20$ \\
\bottomrule
\end{tabular}

\end{apptable}

With the \emph{Separate} scorer, both \emph{CoWM w/ $\gamma{=}0.25$} and \emph{CoWM w/ $\gamma{=}1$} actors achieve higher success than the \emph{CoWM} actor (98.53 vs.\ 98.33\%). With the \emph{CoWM} scorer, this ordering reverses (\emph{CoWM} at 98.33\% vs.\ 98.17\% for $\gamma{=}0.25$ and 98.08\% for $\gamma{=}1$). Across all six matched pairs on the diagonal, \emph{CoWM} achieves the highest mean Selection success (98.33\%), outperforming \emph{CoWM w/o AIC} (98.22\%), \emph{Shared ViT} (98.19\%), \emph{CoWM w/ $\gamma{=}0.25$} (98.14\%), \emph{CoWM w/ $\gamma{=}1$} (97.89\%), and \emph{Separate} (97.83\%).

\section{Candidate Ranking, Latent Readouts, and Policy Diagnostics}
\label{app:candidates}

\subsection{Common-pool ranking}
Each proposal pool is generated by CoWM using its standard-task Selection proposal settings (Table~\ref{tab:settings}) without refinement. We execute each proposal from the restored state for all 25 actions and record outcomes every five steps. Scorers rank the same proposals using their own encoders and action normalizers. The CoWM-family scorers (\emph{Separate}, \emph{Shared ViT}, \emph{CoWM w/o AIC}, and \emph{CoWM}) follow Table~\ref{tab:coupling_variants}, where \emph{Shared ViT} uses its recorded-action predictor.

For physical cost $c_s$ and proposal pool $\mathcal A_s$, the regret of selecting by predicted cost $J$ is
\begin{equation}
 r_s=c_s\!\left(\operatorname*{arg\,min}_{a\in\mathcal A_s}J(a)\right)
       -\min_{a\in\mathcal A_s}c_s(a).
\end{equation}
Physical cost averages errors at the five horizons. TwoRoom uses agent-position distance, Reacher uses joint-angle distance in radians, and Cube-Single uses block-position distance in meters. PushT takes the maximum of the joint agent/block-position error divided by 20 pixels and the wrapped block-yaw error divided by $\pi/9$. Uniform averages regret over the pool. CoWM-family scorers use five-horizon MSE Equal, and LeWM~\cite{maes2026lewm} uses its registered scoring interface.

\begin{apptable}
\caption{\textbf{Common-pool physical regret.} Mean$\pm$SD follows the main-table seed protocol (Appendix~\ref{app:tasks_cohorts_statistics}) on the fixed pool. $\Delta$ is scorer minus CoWM. Bold marks the lowest mean in each task.}
\label{tab:ranking_complete}
\centering\small
\setlength{\tabcolsep}{9pt}
\renewcommand{\arraystretch}{1.08}
\begin{tabular}{@{}lll@{\,${}\pm{}$\,}ll@{}}
\toprule
Task & Scorer & \multicolumn{2}{c}{Regret} & \multicolumn{1}{c}{$\Delta$ vs.\ CoWM} \\
\midrule
\multirow{6}{*}{TwoRoom} & Uniform & $7.2044$ & $0.4250$ & $+6.0178$ \\
 & LeWM & $1.4552$ & $0.3231$ & $+0.2686$ \\
 & Separate & $1.6511$ & $0.8068$ & $+0.4645$ \\
 & Shared ViT & $1.7530$ & $0.8575$ & $+0.5664$ \\
 & CoWM w/o AIC & $1.5354$ & $0.5117$ & $+0.3488$ \\
 & CoWM & $\mathbf{1.1866}$ & $0.6712$ & $\phantom{+}0.0000$ \\
\midrule
\multirow{6}{*}{PushT} & Uniform & $0.2983$ & $0.0235$ & $+0.2441$ \\
 & LeWM & $0.0832$ & $0.0299$ & $+0.0290$ \\
 & Separate & $0.0573$ & $0.0258$ & $+0.0031$ \\
 & Shared ViT & $0.0585$ & $0.0302$ & $+0.0042$ \\
 & CoWM w/o AIC & $0.0551$ & $0.0307$ & $+0.0009$ \\
 & CoWM & $\mathbf{0.0542}$ & $0.0346$ & $\phantom{+}0.0000$ \\
\midrule
\multirow{6}{*}{Reacher} & Uniform & $0.1401$ & $0.0037$ & $+0.1221$ \\
 & LeWM & $0.0191$ & $0.0038$ & $+0.0011$ \\
 & Separate & $0.0188$ & $0.0047$ & $+0.0008$ \\
 & Shared ViT & $0.0198$ & $0.0039$ & $+0.0019$ \\
 & CoWM w/o AIC & $0.0193$ & $0.0038$ & $+0.0013$ \\
 & CoWM & $\mathbf{0.0180}$ & $0.0043$ & $\phantom{+}0.0000$ \\
\midrule
\multirow{6}{*}{Cube-Single} & Uniform & $0.00910$ & $0.00045$ & $+0.00763$ \\
 & LeWM & $0.00151$ & $0.00035$ & $+0.00004$ \\
 & Separate & $0.00250$ & $0.00055$ & $+0.00103$ \\
 & Shared ViT & $0.00191$ & $0.00037$ & $+0.00045$ \\
 & CoWM w/o AIC & $0.00157$ & $0.00025$ & $+0.00010$ \\
 & CoWM & $\mathbf{0.00147}$ & $0.00039$ & $\phantom{+}0.00000$ \\
\bottomrule
\end{tabular}

\end{apptable}

\subsection{Physical-state readouts from observed and predicted latents}
\label{app:complete_probes}
We fit ridge and MLP readouts separately on the frozen main-table CoWM and LeWM checkpoints (Appendix~\ref{app:tasks_cohorts_statistics}), using the same frames, physical targets, and splits for both models. $O\to O$ fits and tests on observed-image latents. $P\to P$ uses latents predicted five actions ahead, from CoWM's first causal prefix output or LeWM's three-frame history.

Readouts are trained on 800/100/100 disjoint train/validation/test episodes (excluding main-table evaluation episodes on Scene) with standardized inputs and targets. We use validation-tuned ridge regression and a two-layer 256-unit ReLU MLP trained with Adam. On Scene, we probe the five attributes in its success predicate.

\begin{table}[tbp]
\caption{\textbf{Physical-state readouts.} Standardized MSE is averaged within each test episode and then across the 100 episodes. MLP entries report mean$\pm$sample SD over readout seeds 0, 1, and 2. Bold marks the lower error when it is at least 25\% below the other model's error. Task summaries in the main paper weight attributes equally within each readout type and latent domain.}
\label{tab:d2_readouts}
\centering\footnotesize
\setlength{\tabcolsep}{6pt}
\renewcommand{\arraystretch}{1.02}
\begin{tabular}{@{}lllrr@{\hspace{\tabcolsep}}p{8pt}@{\hspace{\tabcolsep}}rr@{}}
\toprule
 & & & \multicolumn{2}{c}{Linear} & & \multicolumn{2}{c}{MLP} \\
\cmidrule(lr){4-5}\cmidrule(l){7-8}
Task & Attribute & Model & \multicolumn{1}{c}{$O\to O$} & \multicolumn{1}{c}{$P\to P$} & & \multicolumn{1}{c}{$O\to O$} & \multicolumn{1}{c}{$P\to P$} \\
\midrule
\multirow{2}{*}{TwoRoom} & \multirow{2}{*}{Agent position} & LeWM & $0.0020$ & $0.0029$ & & $\mathbf{0.0002}\,{\scriptstyle\pm\,0.0000}$ & $0.0010\,{\scriptstyle\pm\,0.0000}$ \\
 &  & CoWM & $\mathbf{0.0012}$ & $0.0034$ & & $0.0003\,{\scriptstyle\pm\,0.0000}$ & $0.0012\,{\scriptstyle\pm\,0.0001}$ \\
\midrule
\multirow{6}{*}{PushT} & \multirow{2}{*}{Agent position} & LeWM & $0.0327$ & $0.0308$ & & $0.0020\,{\scriptstyle\pm\,0.0001}$ & $0.0022\,{\scriptstyle\pm\,0.0000}$ \\
 &  & CoWM & $\mathbf{0.0068}$ & $\mathbf{0.0068}$ & & $\mathbf{0.0010}\,{\scriptstyle\pm\,0.0002}$ & $\mathbf{0.0015}\,{\scriptstyle\pm\,0.0001}$ \\
\addlinespace[1.5pt]
 & \multirow{2}{*}{Block position} & LeWM & $0.0526$ & $0.0508$ & & $0.0150\,{\scriptstyle\pm\,0.0023}$ & $0.0149\,{\scriptstyle\pm\,0.0011}$ \\
 &  & CoWM & $0.0441$ & $0.0414$ & & $\mathbf{0.0105}\,{\scriptstyle\pm\,0.0005}$ & $0.0129\,{\scriptstyle\pm\,0.0011}$ \\
\addlinespace[1.5pt]
 & \multirow{2}{*}{Block yaw} & LeWM & $0.2224$ & $0.2155$ & & $\mathbf{0.0528}\,{\scriptstyle\pm\,0.0094}$ & $\mathbf{0.0512}\,{\scriptstyle\pm\,0.0027}$ \\
 &  & CoWM & $0.2525$ & $0.2300$ & & $0.0945\,{\scriptstyle\pm\,0.0062}$ & $0.1145\,{\scriptstyle\pm\,0.0075}$ \\
\midrule
\multirow{4}{*}{Reacher} & \multirow{2}{*}{Joint position} & LeWM & $0.3929$ & $0.3929$ & & $0.3954\,{\scriptstyle\pm\,0.0014}$ & $0.3918\,{\scriptstyle\pm\,0.0053}$ \\
 &  & CoWM & $0.3892$ & $0.3897$ & & $0.3925\,{\scriptstyle\pm\,0.0021}$ & $0.3922\,{\scriptstyle\pm\,0.0001}$ \\
\addlinespace[1.5pt]
 & \multirow{2}{*}{Joint velocity} & LeWM & $1.0028$ & $0.9941$ & & $1.0034\,{\scriptstyle\pm\,0.0005}$ & $1.0029\,{\scriptstyle\pm\,0.0005}$ \\
 &  & CoWM & $1.0026$ & $\mathbf{0.5287}$ & & $1.0022\,{\scriptstyle\pm\,0.0008}$ & $1.0022\,{\scriptstyle\pm\,0.0006}$ \\
\midrule
\multirow{16}{*}{Cube-Single} & \multirow{2}{*}{Joint position} & LeWM & $0.3416$ & $0.3399$ & & $0.3603\,{\scriptstyle\pm\,0.0024}$ & $0.3600\,{\scriptstyle\pm\,0.0023}$ \\
 &  & CoWM & $0.3224$ & $0.3190$ & & $0.3298\,{\scriptstyle\pm\,0.0016}$ & $0.3297\,{\scriptstyle\pm\,0.0017}$ \\
\addlinespace[1.5pt]
 & \multirow{2}{*}{Joint velocity} & LeWM & $0.9516$ & $0.9498$ & & $0.9144\,{\scriptstyle\pm\,0.0079}$ & $0.8965\,{\scriptstyle\pm\,0.0029}$ \\
 &  & CoWM & $\mathbf{0.6287}$ & $\mathbf{0.5104}$ & & $\mathbf{0.4136}\,{\scriptstyle\pm\,0.0029}$ & $\mathbf{0.3951}\,{\scriptstyle\pm\,0.0019}$ \\
\addlinespace[1.5pt]
 & \multirow{2}{*}{End-effector position} & LeWM & $0.0124$ & $0.0114$ & & $0.0024\,{\scriptstyle\pm\,0.0001}$ & $0.0024\,{\scriptstyle\pm\,0.0001}$ \\
 &  & CoWM & $\mathbf{0.0019}$ & $\mathbf{0.0018}$ & & $\mathbf{0.0006}\,{\scriptstyle\pm\,0.0000}$ & $\mathbf{0.0007}\,{\scriptstyle\pm\,0.0001}$ \\
\addlinespace[1.5pt]
 & \multirow{2}{*}{End-effector yaw} & LeWM & $1.0027$ & $1.0020$ & & $1.1814\,{\scriptstyle\pm\,0.0338}$ & $1.1743\,{\scriptstyle\pm\,0.0225}$ \\
 &  & CoWM & $0.9547$ & $0.9492$ & & $1.0105\,{\scriptstyle\pm\,0.0187}$ & $1.0142\,{\scriptstyle\pm\,0.0217}$ \\
\addlinespace[1.5pt]
 & \multirow{2}{*}{Gripper opening} & LeWM & $0.0984$ & $0.0948$ & & $0.0239\,{\scriptstyle\pm\,0.0004}$ & $0.0173\,{\scriptstyle\pm\,0.0005}$ \\
 &  & CoWM & $\mathbf{0.0104}$ & $\mathbf{0.0090}$ & & $\mathbf{0.0080}\,{\scriptstyle\pm\,0.0002}$ & $\mathbf{0.0068}\,{\scriptstyle\pm\,0.0001}$ \\
\addlinespace[1.5pt]
 & \multirow{2}{*}{Block position} & LeWM & $0.0089$ & $0.0082$ & & $0.0013\,{\scriptstyle\pm\,0.0001}$ & $0.0015\,{\scriptstyle\pm\,0.0001}$ \\
 &  & CoWM & $0.0078$ & $\mathbf{0.0061}$ & & $\mathbf{0.0009}\,{\scriptstyle\pm\,0.0001}$ & $\mathbf{0.0010}\,{\scriptstyle\pm\,0.0000}$ \\
\addlinespace[1.5pt]
 & \multirow{2}{*}{Block quaternion} & LeWM & $0.8029$ & $0.7944$ & & $0.9131\,{\scriptstyle\pm\,0.0626}$ & $0.8948\,{\scriptstyle\pm\,0.0242}$ \\
 &  & CoWM & $0.7390$ & $0.7309$ & & $0.7656\,{\scriptstyle\pm\,0.0126}$ & $0.7619\,{\scriptstyle\pm\,0.0123}$ \\
\addlinespace[1.5pt]
 & \multirow{2}{*}{Block yaw} & LeWM & $1.0472$ & $1.0457$ & & $1.1537\,{\scriptstyle\pm\,0.0289}$ & $1.1613\,{\scriptstyle\pm\,0.0342}$ \\
 &  & CoWM & $1.0249$ & $1.0311$ & & $1.0823\,{\scriptstyle\pm\,0.0177}$ & $1.0723\,{\scriptstyle\pm\,0.0159}$ \\
\midrule
\multirow{10}{*}{Scene} & \multirow{2}{*}{Block position} & LeWM & $1.2049$ & $1.1979$ & & $1.2047\,{\scriptstyle\pm\,0.0186}$ & $1.2109\,{\scriptstyle\pm\,0.0160}$ \\
 &  & CoWM & $\mathbf{0.7621}$ & $\mathbf{0.5856}$ & & $\mathbf{0.6374}\,{\scriptstyle\pm\,0.0167}$ & $\mathbf{0.6869}\,{\scriptstyle\pm\,0.0417}$ \\
\addlinespace[1.5pt]
 & \multirow{2}{*}{Button 0 state} & LeWM & $1.3465$ & $1.3423$ & & $1.1667\,{\scriptstyle\pm\,0.0289}$ & $1.1668\,{\scriptstyle\pm\,0.0150}$ \\
 &  & CoWM & $\mathbf{0.9633}$ & $\mathbf{0.9510}$ & & $1.2632\,{\scriptstyle\pm\,0.0237}$ & $1.2582\,{\scriptstyle\pm\,0.0509}$ \\
\addlinespace[1.5pt]
 & \multirow{2}{*}{Button 1 state} & LeWM & $1.0891$ & $1.0915$ & & $1.1248\,{\scriptstyle\pm\,0.0410}$ & $1.1117\,{\scriptstyle\pm\,0.0396}$ \\
 &  & CoWM & $0.9875$ & $0.9046$ & & $1.2753\,{\scriptstyle\pm\,0.0806}$ & $1.2502\,{\scriptstyle\pm\,0.0365}$ \\
\addlinespace[1.5pt]
 & \multirow{2}{*}{Drawer position} & LeWM & $1.2132$ & $1.2173$ & & $1.1564\,{\scriptstyle\pm\,0.0354}$ & $1.1952\,{\scriptstyle\pm\,0.0306}$ \\
 &  & CoWM & $1.0901$ & $1.0613$ & & $1.1604\,{\scriptstyle\pm\,0.0388}$ & $1.2204\,{\scriptstyle\pm\,0.0375}$ \\
\addlinespace[1.5pt]
 & \multirow{2}{*}{Window position} & LeWM & $1.3229$ & $1.3400$ & & $1.2374\,{\scriptstyle\pm\,0.0229}$ & $1.2438\,{\scriptstyle\pm\,0.0090}$ \\
 &  & CoWM & $1.0074$ & $\mathbf{0.9863}$ & & $1.1515\,{\scriptstyle\pm\,0.0401}$ & $1.2154\,{\scriptstyle\pm\,0.0492}$ \\
\bottomrule
\end{tabular}

\end{table}

\subsection{LeFlow failure diagnostics on Scene}
\label{app:scene_diagnostics}
On the frozen Scene pairs (Appendix~\ref{app:tasks_cohorts_statistics}), we pair the CoWM and LeFlow~\cite{huang2026leflow} actors with each scorer under their main-table settings (Appendix~\ref{app:cowm_inference}), omitting refinement. Each scorer uses its own encoder and action normalizer.

For the decoder diagnostic, LeFlow's frozen encoder embeds demonstration frames at offsets $0,5,\ldots,25$ and its inverse dynamics model decodes the five adjacent transitions. As a reference control, recorded-action replay directly executes the recorded demonstration actions.

\begin{apptable}
\caption{\textbf{Scene diagnostics.} Success (\%) reports mean$\pm$sample SD following the main-table protocol (Appendix~\ref{app:tasks_cohorts_statistics}). First 25 reports success within the initial action chunk on the same episodes. The demonstrated-latent and action-replay controls use privileged inputs.}
\label{tab:scene_leflow_diagnostics}
\centering\small
\setlength{\tabcolsep}{10pt}
\renewcommand{\arraystretch}{1.10}
\begin{tabular}{@{}llrr@{}}
\toprule
Actor / reference & Scorer & \multicolumn{1}{c}{Success (\%)} & \multicolumn{1}{c}{First 25 (\%)} \\
\midrule
CoWM & CoWM & \sr{65.00}{6.66} & \sr{58.33}{7.84} \\
CoWM & LeWM & \sr{59.33}{9.69} & \sr{51.00}{4.86} \\
LeFlow & LeWM & \sr{9.67}{1.51} & \sr{7.67}{0.82} \\
LeFlow & CoWM & \sr{10.00}{4.56} & \sr{7.67}{3.20} \\
\midrule
\multicolumn{4}{@{}l}{\textit{Privileged controls}} \\
\addlinespace[2pt]
Demonstrated latents $\to$ LeFlow IDM & \multicolumn{1}{c}{\textemdash} & \sr{8.67}{2.73} & \sr{8.00}{2.83} \\
Recorded actions & \multicolumn{1}{c}{\textemdash} & \sr{95.33}{3.27} & \sr{95.00}{3.95} \\
\bottomrule
\end{tabular}

\end{apptable}

Replacing LeWM with the CoWM scorer changes LeFlow success from 29/300 to 30/300, with 14 rescues and 13 losses. With demonstrated latents, LeFlow reaches 24/300 successes in the first 25 actions, versus 285/300 for recorded-action replay. The higher LeWM block-position readout error in Table~\ref{tab:d2_readouts} is consistent with these results, while the individual contributions of the encoder and decoder remain unresolved.

\section{Implementation Details and Evaluation Protocols}
\label{app:architecture}

\subsection{Architecture and training}
\label{app:training_recipe}
CoWM encodes $224\times224$ RGB observations into 192-dimensional latents. The four standard tasks use randomly initialized ViT-Tiny/14 (12 layers, width 192, 3 heads), and the four extended tasks use ImageNet-pretrained DeiT-Tiny/16~\cite{touvron2021deit} with the same depth and width. A two-layer projector ($192\to2048\to192$, BatchNorm, GELU) maps the CLS token to the latent space, forming $f_\phi$. The shared DiT~\cite{peebles2023dit} has six layers, width 192, six heads, and MLP width 768.

Because the one-step estimate $\tilde{\mathbf a}$ avoids multi-step unrolling during training and its error scales with $1-\tau$, we linearly downweight low-$\tau$ estimates and sample $m\sim\operatorname{Bernoulli}(p_e)$ at zero-based epoch $e$ in \mainref{eq:action_mixture}{the action-input mixture}, with
\begin{equation}
 \begin{aligned}
  p_e&=\min(e/10,0.5),\qquad
  \omega_m(\tau)=(1-m)+m\min(\tau/0.2,1),\\
  \mathcal L_{\rm fut}&=\mathbb E\!\left[\omega_m(\tau)\operatorname{mse}\!\left(F_\theta(z_0,\mathbf a^{\rm in}),\mathbf z_{1:H}\right)\right].
 \end{aligned}
 \label{eq:coupling_schedule}
\end{equation}
Both input and target embeddings receive gradients without an EMA target encoder, with SIGReg~\cite{balestriero2025lejepa} applied to encoded observations $z_{0:H}$ (excluding predicted latents) averaged across time steps. CoWM, LeWM~\cite{maes2026lewm}, and LeFlow~\cite{huang2026leflow} train for 10 epochs per stage with single-GPU batch size 128 across all eight tasks, as do Sub-JEPA~\cite{zhao2026subjepa} and Fast-LeWM~\cite{gao2026fastlewm} on the extended tasks. All baselines keep their original objectives and optimizers. CoWM uses AdamW (learning rate $5\times10^{-5}$, weight decay $10^{-3}$) with gradient-norm clipping at 1.0. LeFlow trains its planner and inverse dynamics model on its frozen batch-128 LeWM. On the standard tasks, Fast-LeWM uses reproduced checkpoints (batch size 128 on TwoRoom, PushT, and Reacher, and 32 on Cube-Single).

\subsection{Benchmarks and evaluation protocol}
\label{app:evaluation}
\label{app:tasks_cohorts_statistics}
Locally trained main-table models use training seed 3072 (whereas $^\dagger$ marks released weights), and all closed-loop evaluations use six evaluation seeds $\{42,100,1234,2026,3407,4444\}$, reporting sample SD across evaluation seeds after averaging tasks within each seed for macro means. Three-training-seed studies average evaluation seeds and tasks within each training seed before computing sample SD across seeds 3072, 4096, and 5120.

All evaluations use the 25/25/50 protocol (25-step goal offset, 25-action execution interval, 50-step budget). For each task and evaluation seed, we freeze 50 initially failing observation--goal pairs by excluding and replacing pairs already successful at reset, and reuse the same frozen cohorts across all compared methods, training seeds, and follow-up studies. Each rollout restores the recorded physical start state and $+25$-step goal state, with the evaluation seed fixing cohort sampling, environment reset, and planner randomness.

Across all eight tasks, an episode succeeds if it satisfies the task criterion relative to the goal image's physical state on any post-action step 1--50. The four standard tasks follow the default LeWM~\cite{maes2026lewm} success criteria. For the extended tasks, success requires block, drawer, and window position errors each $\leq 0.04$\,m with both button states matching on Scene, planar $(x,z)$ fingertip distance $\leq 0.03$\,m from the goal-image tip relative to the hinge on Finger, selected-object position distance $\leq 0.04$\,m on Cube-Double, and object position distance $<0.05$\,m on FetchSlide (Anytime Reach). Extended-task trajectories come from OGBench~\cite{park2025ogbench} (Scene, Cube-Double), DeepMind Control~\cite{tassa2018dmcontrol} (Finger), and PhysiCalWorld~\cite{luo2026physicalworld} (FetchSlide~\cite{plappert2018multigoal}).

\subsection{Inference configurations and refinement}
\label{app:cowm_inference}
\label{app:local_correction}
\paragraph{CoWM inference.}
All modes run in FP32 with Euler integration and no proposal prior (Table~\ref{tab:settings}).

\begin{apptable}
\caption{\textbf{Main-table CoWM inference.} $N$: candidate count for Selection and Refinement. $S$: flow steps shared across all three modes. Cost weights: Equal averages all five horizons, Endpoint uses the last, Last2 uses $(0,0,0,0.5,0.5)$, and Mix75 uses $(0.05,0.05,0.05,0.05,0.80)$. $K$, $\eta$, and $R$: refinement updates, step size, and RMS displacement radius.}
\label{tab:settings}
\centering\small
\setlength{\tabcolsep}{10pt}
\renewcommand{\arraystretch}{1.10}
\begin{tabular}{@{}lcclcr@{.}lr@{.}l@{}}
\toprule
 & & & & \multicolumn{5}{c}{Refinement} \\
\cmidrule(l){5-9}
Task & $N$ & $S$ & Goal cost & $K$ & \multicolumn{2}{c}{$\eta$} & \multicolumn{2}{c}{$R$} \\
\midrule
TwoRoom & 64 & 2 & MSE Endpoint & 3 & 0 & 005 & 0 & 2 \\
PushT & 64 & 2 & MSE Last2 & 1 & 0 & 005 & 0 & 2 \\
Reacher & 64 & 2 & MSE Equal & 3 & 0 & 005 & 0 & 2 \\
Cube-Single & 64 & 2 & MSE Endpoint & 3 & 0 & 005 & 0 & 2 \\
\midrule
Scene & 64 & 2 & MAE Endpoint & 1 & 0 & 0005 & 0 & 2 \\
Finger & 256 & 16 & MSE Endpoint & 1 & 0 & 0005 & 0 & 2 \\
Cube-Double & 64 & 2 & MSE Endpoint & 2 & 0 & 02 & 0 & 03 \\
FetchSlide & 32 & 16 & MSE Mix75 & 1 & 0 & 005 & 0 & 2 \\
\bottomrule
\end{tabular}
\end{apptable}

\paragraph{Selected-sequence refinement.}
In normalized action coordinates, each Refinement update takes the form
\begin{equation}
 g^j=\nabla_{\mathbf a}J(\mathbf a^j),\qquad
 \mathbf a^{j+1}
 =\Pi_{\mathcal B_R(\mathbf a^0)}
 \left(
  \mathbf a^j-\eta
  \frac{g^j}{\max(\operatorname{RMS}(g^j),\varepsilon)}
 \right),
 \label{eq:refine}
\end{equation}
for $j=0,\ldots,K-1$, where $\operatorname{RMS}$ is taken over all coordinates in the sequence, $\varepsilon>0$ guards division by zero, and $\Pi_{\mathcal B_R(\mathbf a^0)}$ projects onto the ball of RMS radius $R$ centered at $\mathbf a^0$. Refined actions are denormalized and clipped to environment action bounds where required.

\paragraph{Official baseline inference.}
LeFlow~\cite{huang2026leflow} uses 16 Euler steps, 64 candidates, MSE Endpoint frozen-world-model rollout distance, and history length 3. LeWM~\cite{maes2026lewm} and Sub-JEPA~\cite{zhao2026subjepa} use CEM~\cite{rubinstein2004cross} with 300 candidates, 30 iterations, 30 elites, initial variance 1, and history length 3. Fast-LeWM and Fast-LeWM-SC~\cite{gao2026fastlewm} use the same CEM budget with history length 1 and self-consistency weight 0 or 1 (2+3 block split).

\subsection{Additional baselines on the standard tasks}
\label{app:additional_baselines}
We compare CoWM with LeFlow~\cite{huang2026leflow}, the strongest baseline in the main standard-task comparison, alongside LeWAM~\cite{fu2026lewam}, INTACT~\cite{sun2026intact}, Fast-JEPA~\cite{zhang2026fastjepa}, SMWM~\cite{ivashkov2026sensorimotor}, and PRISM~\cite{wang2026prism}. Closed-loop success on the frozen cohorts and single-call decision latency are reported in Tables~\ref{tab:additional_baseline_success} and~\ref{tab:additional_baseline_device_latency}, following the protocols in Appendices~\ref{app:evaluation} and~\ref{app:timing_protocol}, respectively.

LeWAM is trained from scratch under the same 10-epoch, batch-128 budget and plans with 8 Euler steps, 32 candidates, and 5 Adam updates per candidate. INTACT Direct and Guarded A use the released task-specific E1 checkpoints; Guarded A retains the Direct plan and best candidate across 3 CEM rounds of 128 candidates with 16 elites scored by terminal latent distance, plus 1 final-mean rescore. SMWM and PRISM use released weights, planning with CEM~\cite{rubinstein2004cross} using 300 candidates, 30 iterations, and 30 elites, and MPPI~\cite{williams2017mppi} with a Product-of-Gaussians prior using 128 candidates, 30 iterations, and temperature 0.5, respectively.

We reproduce Fast-JEPA using the authors' official implementation and default training configuration. Its planner runs 2 CEM rounds of 64 candidates with 8 elites scored by terminal latent distance, followed by a final evaluation of the distribution mean. At reset, the action history is initialized with the 5 preceding recorded actions, using zero padding when shorter, and is updated with executed actions thereafter.

\begin{apptable}
\caption{\textbf{Closed-loop success of additional baselines on the four standard tasks (\%).} Mean$\pm$sample SD over six evaluation seeds of 50 episodes per task, weighting the four tasks equally within each seed. The replanning interval is 25 steps. $^\dagger$Released model weights.}
\label{tab:additional_baseline_success}
\centering\small
\setlength{\tabcolsep}{3.2pt}
\renewcommand{\arraystretch}{1.10}
\begin{tabular}{@{}lrrrrr@{}}
\toprule
Method & \multicolumn{1}{c}{TwoRoom} & \multicolumn{1}{c}{PushT} & \multicolumn{1}{c}{Reacher} & \multicolumn{1}{c}{Cube-Single} & \multicolumn{1}{c}{Mean} \\
\midrule
LeFlow~\cite{huang2026leflow} & \sr{99.67}{0.82} & \sr{96.33}{3.88} & \sr{89.00}{5.62} & \sr{100.00}{0.00} & \sr{96.25}{1.60} \\
LeWAM~\cite{fu2026lewam} & \sr{100.00}{0.00} & \sr{94.00}{3.58} & \sr{91.33}{3.50} & \sr{100.00}{0.00} & \sr{96.33}{0.75} \\
INTACT Direct~\cite{sun2026intact}$^\dagger$ & \sr{100.00}{0.00} & \sr{86.33}{4.46} & \sr{98.67}{1.63} & \sr{100.00}{0.00} & \sr{96.25}{1.41} \\
INTACT Guarded A~\cite{sun2026intact}$^\dagger$ & \sr{100.00}{0.00} & \sr{92.33}{4.97} & \sr{97.67}{1.51} & \sr{99.67}{0.82} & \sr{97.42}{1.28} \\
Fast-JEPA~\cite{zhang2026fastjepa} & \sr{99.00}{1.67} & \sr{88.00}{2.53} & \sr{94.33}{1.97} & \sr{98.67}{1.03} & \sr{95.00}{0.77} \\
SMWM + CEM~\cite{ivashkov2026sensorimotor}$^\dagger$ & \sr{88.00}{7.04} & \sr{82.33}{6.25} & \sr{72.00}{4.90} & \sr{67.33}{6.77} & \sr{77.42}{3.34} \\
PRISM + MPPI~\cite{wang2026prism}$^\dagger$ & \sr{85.33}{5.01} & \sr{81.33}{6.41} & \sr{61.67}{7.74} & \sr{75.00}{5.62} & \sr{75.83}{4.03} \\
\midrule
\cowmp & \sr{99.00}{1.10} & \sr{96.00}{2.53} & \sr{81.33}{4.84} & \sr{100.00}{0.00} & \sr{94.08}{1.36} \\
\cowms & \sr{99.67}{0.82} & \sr{97.67}{2.34} & \sr{95.67}{2.94} & \sr{100.00}{0.00} & \sr{98.25}{0.42} \\
\cowmr & \sr{99.67}{0.82} & \sr{98.00}{2.19} & \sr{97.00}{2.76} & \sr{100.00}{0.00} & \sr{98.67}{0.93} \\
\bottomrule
\end{tabular}
\end{apptable}

\begin{apptable}
\caption{\textbf{Four-platform decision latency of additional baselines (ms).} Mean single-call observation-to-action latency over the four standard tasks. GPU timings use CUDA Graph and Raspberry Pi 5 timings use PyTorch on CPU. We use ten warm-up calls and 250 timed calls per task unless marked $^{*}$ (ten timed calls per task).}
\label{tab:additional_baseline_device_latency}
\centering\small
\setlength{\tabcolsep}{5pt}
\renewcommand{\arraystretch}{1.10}
\begin{tabular}{@{}lrrrr@{}}
\toprule
Method & \shortstack{Desktop\\RTX 4090} & \shortstack{Laptop\\RTX 3060} & \shortstack{Jetson\\Orin Nano} & \shortstack{Raspberry Pi 5\\CPU} \\
\midrule
\cowmp & 4.33 & 16.65 & 37.87 & 338.12 \\
\cowms & 5.67 & 18.53 & 65.16 & 739.73 \\
\cowmr & 8.98 & 25.89 & 101.20 & 822.68 \\
\midrule
INTACT Direct & 8.50 & 23.49 & 67.87 & 584.79 \\
Fast-JEPA & 10.32 & 19.55 & 109.87 & 1,229.44 \\
LeFlow & 16.26 & 58.13 & 351.48 & 6,830.68 \\
INTACT Guarded A & 44.38 & 132.86 & 553.77 & 7,736.52$^{*}$ \\
LeWAM & 121.10 & 521.56 & 2,570.63 & 22,312.60$^{*}$ \\
PRISM + MPPI & 344.27 & 1,481.07 & 6,514.87 & 56,968.46$^{*}$ \\
SMWM + CEM & 1,133.42 & 3,223.63 & 12,139.26 & 54,087.41$^{*}$ \\
\bottomrule
\end{tabular}
\end{apptable}

Overall, \cowms{} at 98.25\% and \cowmr{} at 98.67\% achieve the highest mean success in Table~\ref{tab:additional_baseline_success}, exceeding INTACT Guarded A at 97.42\% and LeWAM at 96.33\%. In Table~\ref{tab:additional_baseline_device_latency}, \cowmp{} is faster than INTACT Direct across all four platforms, and \cowms{} is faster than both Fast-JEPA and INTACT Guarded A on every platform; \cowmr{} also outperforms INTACT Guarded A everywhere and stays faster than Fast-JEPA on three of the four platforms, with Fast-JEPA faster on the RTX 3060 laptop. Unlike the main-table baselines, INTACT Direct also stays below 1,000\,ms on the Raspberry Pi 5, but it reaches only 86.33\% on PushT and trails \cowms{} by 2.00 percentage points on average.

\end{document}